\documentclass[final,onefignum,onetabnum]{siuro/siuro250211}

\usepackage{amsfonts,amssymb}
\usepackage{graphicx}
\graphicspath{{images/}}
\usepackage{booktabs}
\usepackage{tabularx}
\usepackage{enumitem}
\usepackage{microtype}
\usepackage{flafter}

\setlist[enumerate]{leftmargin=.5in}
\setlist[itemize]{leftmargin=.5in}

\newsiamremark{remark}{Remark}

\headers{Library Design and Support Recovery}{M. A. Avlukova et al.}

\title{Library Design and Support Recovery in Sparse Symbolic Regression}
\author{Maria Alexandr Avlukova
\and Natali Becerra
\and Rainne Eliot Busque
\and Mikhail Delos Trinos
\and Sebastian Alexander Prestia}

\dedication{\small\textit{Project advisor: Jimmie Adriazola, Arizona State University}}

\ifpdf
\hypersetup{
  pdftitle={Library Design and Support Recovery in Sparse Symbolic Regression},
  pdfauthor={Maria Alexandr Avlukova, Natali Becerra, Rainne Eliot Busque, Mikhail Delos Trinos, and Sebastian Alexander Prestia}
}
\fi

\begin{document}
\maketitle

\begin{abstract}
Symbolic regression is a well-developed type of machine learning that enables us to discover interpretable mathematical expressions from data. Typically, but not always, one performs this learning when they construct a fixed function library. Thus, the library determines the formulas that it can represent, and how difficult their coefficients are to identify. We examine this dependence through synthetic experiments that range from polynomial and exponential functions to trigonometric compositions and template-guided recovery of the distance, quadratic, and Cardano formulas. These experiments involve comparisons of standard numerical optimization techniques and also help to elucidate prediction error and support retrieval. We find that small prediction residuals can coexist with incorrect coefficients when the design matrix is underdetermined or its columns are nearly dependent. We also detail how sampling intervals and polynomial degrees impact approximation errors. Meanwhile, compositional libraries produce a rapid increase in candidate terms and require enough samples to constrain the resulting regression problem. For distance, quadratic, and cubic formulas, we prescribe the outer template and recover the active terms and coefficients within it. In total, our experiments provide a computational account of the roles of library design, numerical conditioning, sparsification, and prior structural information in sparse symbolic regression.
\end{abstract}

\section{Introduction}\label{sec:introduction}

Symbolic regression seeks an analytic expression $f$ whose values agree with observed input-output pairs, and both the symbolic form of $f$ and its numerical coefficients are unknown. Koza's genetic programming gave an early general-purpose search strategy~\cite{koza1992genetic}, and Schmidt and Lipson used symbolic regression to infer physical laws from experimental measurements~\cite{schmidt2009distilling}. More recent methods include the recursive reductions of Udrescu and Tegmark, which exploit physical structure~\cite{udrescu2020aifeynman}, the neural generators of expression trees of Petersen et al.~\cite{petersen2021deep}, and the hybrid evolutionary search of Cranmer~\cite{cranmer2023pysr}. The benchmark study of La Cava et al.~\cite{lacava2021contemporary} and the review of Makke and Chawla~\cite{makke2024review} score predictive error, expression complexity, and exact recovery separately, because distinct expressions can agree closely on a finite data set.

A common, albeit restricted, formulation begins with a library of candidate functions that we prescribe. Let $z_i$ denote the $i$th sample location, let $b_i$ denote the corresponding observed value, and let $\theta_j$ denote the $j$th candidate function. The design matrix $A\in\mathbb{R}^{N\times K}$ has entries $A_{ij}=\theta_j(z_i)$, and a sparse coefficient vector $c\in\mathbb{R}^K$ selects a small number of library terms to form the model $Ac$. One standard estimator solves the optimization problem
\begin{equation}\label{eq:intro-lasso}
\min_{c\in\mathbb{R}^K}\frac{1}{2}\lVert Ac-b\rVert_2^2+\lambda\lVert c\rVert_1 .
\end{equation}
The $\ell_1$ penalty in this estimator, the lasso of Tibshirani~\cite{tibshirani1996lasso}, drives many entries of $c$ to zero. The iterative shrinkage-thresholding algorithm of Daubechies, Defrise, and De Mol~\cite{daubechies2004iterative} and its accelerated version by Beck and Teboulle~\cite{beck2009fista} apply the proximal map of the $\ell_1$ norm at each step. The sparse identification of nonlinear dynamics (SINDy) of Brunton, Proctor, and Kutz~\cite{brunton2016sindy} instead alternates least-squares fits with hard thresholding. Rudy et al.~\cite{rudy2017pde} extended library-based regression to partial differential equations, and Zheng et al.~\cite{zheng2019sr3} placed several sparse regression methods in a single relaxed framework.

Once we fix the library, the regression must select the support of $c$ and estimate the coefficients on that support, and a small residual settles neither question. When $K>N$ the design matrix has a nontrivial nullspace, and adding any nullspace vector to $c$ leaves the residual unchanged, although assumptions on the sparsity of $c$ can still single out one solution. Nearly dependent columns allow substantially different coefficient vectors to make almost identical predictions. When we truncate an infinite series, a finite library can also miss part of the target. Each of these three situations produces its own kind of coefficient error. Gautschi showed that Vandermonde-type matrices can be severely ill-conditioned~\cite{gautschi1990vandermonde}, and forming the normal equations squares the two-norm condition number~\cite{golub2013matrix,higham2002accuracy}. Because every target in this paper is synthetic, we know the true coefficients and can measure support and coefficient reconstruction directly.

Compositions make library selection harder. Each candidate inner expression can be combined with several outer functions, the number of columns grows rapidly, and different candidates can be nearly indistinguishable on a restricted sample domain. Udrescu and Tegmark control this growth with separability, symmetry, and dimensional analysis~\cite{udrescu2020aifeynman}, Cranmer et al.\ build inductive biases into graph networks before extracting symbolic models~\cite{cranmer2020inductive}, and Kamienny et al.\ train a transformer on expressions generated from a fixed set of operators~\cite{kamienny2022end}. Our experiments keep the optimization methods elementary and vary the candidate library, the sample set, and the prescribed compositional template. With known target coefficients, the experiments distinguish failures caused by the library from failures caused by the numerical solve.

\Cref{Section3} reconstructs the area of a circle and a quadratic polynomial from libraries whose active terms are known, then appends unrelated candidate functions and compares prediction error with coefficient error. \Cref{Section4} fits finite monomial approximations of $e^t$ and $e^{at}$ and varies the polynomial degree, the sampling interval, the number of samples, and the least-squares solver. \Cref{Section5} enlarges trigonometric libraries from hundreds to thousands of candidate terms and then fits unknown coefficients inside prescribed square-root and cube-root templates for the distance, quadratic, and Cardano formulas. \Cref{sec:stirling} applies sequential thresholded least squares to the logarithm of Stirling's series and varies the size of the library.

Our method accurately reconstructs finite polynomial targets when the samples resolve the relevant columns. Appending unrelated functions to the library leaves the prediction residual small while spreading coefficient weight over columns that should vanish. In the exponential examples the polynomial degree and the sampling interval control the truncation error, while correlated columns and the normal equations degrade the computed coefficients. Additional samples resolve underdetermined systems and leave truncation and near-dependence among columns in place. The trigonometric libraries need more data for support reconstruction as they grow, and the algebraic examples reconstruct the active monomials and coefficients once we prescribe the outer compositional form.

The algorithms in this paper are established. Our contribution is a controlled comparison of support retrieval across libraries of different size, column dependence, and compositional structure, with coefficient-level diagnostics that expose cases where prediction error misjudges recovery. The scope is fixed-library regression and coefficient identification inside a prescribed template. The distance, quadratic, and Cardano experiments determine the active terms within stated templates and do not search over all symbolic expression trees. The accompanying repository~\cite{ours_research_repo} contains every implementation and data-generation script.

\section{Library Regression Methods and Diagnostics}\label{sec:methods}
\label{Section2}

\subsection{Ordinary Least Squares}
Given a design matrix $A \in \mathbb{R}^{N \times K}$ and observations $b \in \mathbb{R}^N$, ordinary least squares (OLS)~\cite{montgomery2021linear} estimates $c \in \mathbb{R}^K$ by minimizing
\begin{align}
\|Ac-b\|_2^2 ,
\label{eq:ols}
\end{align}
where $\|\cdot\|_2$ denotes the $\ell_2$ norm. OLS fits the data $(A,b)$ but generally returns a dense $c$, and a reconstructed formula is interpretable when $c$ has few nonzero entries. Most regressions in this paper therefore minimize the lasso objective \eqref{eq:intro-lasso}, where $\|\cdot\|_1$ denotes the $\ell_1$ norm and $\lambda$ is the penalty parameter. The $\ell_1$ term is not differentiable where a component of $c$ vanishes, which rules out plain gradient descent. The experiments use three schemes, FISTA, STLSQ, and a threshold-and-refine pipeline we call LSSR. We describe ISTA first because FISTA accelerates it.

\subsection{ISTA}
Write $f(c)=\tfrac12\|Ac-b\|_2^2$ for the smooth part of the lasso objective and $\eta$ for the step size. The ISTA iteration is
\begin{align}
c^{k+1} &= \operatorname{soft}\big(c^k - \eta \nabla f(c^k),\ \lambda\eta\big),
\end{align}
where $\operatorname{soft}$ denotes the soft-thresholding function
\begin{align}
\operatorname{soft}(z,\tau) &= \operatorname{sign}(z)\max\{|z|-\tau,0\}.
\end{align}
ISTA converges for $\eta = 1/L$~\cite{daubechies2004iterative}, where $L$ is the Lipschitz constant of $\nabla f$. After the iteration, a hard threshold sets small entries of $c$ to zero and an OLS solve refits the surviving coefficients. Our implementation is in the accompanying repository.

\subsection{FISTA}
Beck and Teboulle accelerated ISTA with a Nesterov momentum step~\cite{beck2009fista}. In the same notation the iteration is
\begin{equation}
c^{k+1}
= \operatorname{soft}_{\lambda/L}
\left(
y^k-\frac{1}{L}A^{\mathsf T}(Ay^k-b)
\right),
\end{equation}
\begin{equation}
t_{k+1}
= \frac{1+\sqrt{1+4t_k^2}}{2},
\qquad
y^{k+1}
= c^{k+1}+\frac{t_k-1}{t_{k+1}}
\left(c^{k+1}-c^k\right),
\end{equation}
with momentum weight $\beta_k = (t_k -1)/t_{k+1}$. The iteration again converges for step size $1/L$~\cite{beck2009fista}. As with ISTA, a hard threshold and an OLS refit on the surviving coefficients follow the iteration. Unless stated otherwise, the cutoff is $0.5$ and $\lambda = 0.5$. Our implementation is in the accompanying repository.

\subsection{STLSQ}
\label{sec:stlsq}

Brunton, Proctor, and Kutz introduced sequential thresholded least squares for SINDy~\cite{brunton2016sindy}, does not penalize the $\ell_1$ norm. It alternates an ordinary least-squares solve with a hard threshold until the set of surviving (active) coefficients stops changing. For $A \in \mathbb{R}^{N \times K}$ and $b \in \mathbb{R}^{N}$ it proceeds in four steps.
\begin{enumerate}
    \item \textbf{Least squares.} Solve $\min_{c} \|Ac - b\|_2^2$ for the full, dense coefficient vector $c$, typically with the SVD.
    \item \textbf{Threshold.} Set to zero every coefficient $c_j$ with $|c_j| < \lambda \max_i |c_i|$, where the fraction $\lambda$ is fixed.
    \item \textbf{Refit.} Solve least squares again, restricted to the surviving columns of $A$.
    \item \textbf{Repeat.} Repeat steps 2 and 3 until every surviving coefficient clears the threshold.
\end{enumerate}
In our implementation the threshold fraction $\lambda$ is the one explicit tuning parameter, yet the output also depends on column scaling and numerical rank. STLSQ shares the weakness of fixed-threshold sparsification discussed in \cref{sec:threshold}, since a threshold tuned for one coefficient scale either discards small true coefficients or keeps spurious ones, depending on how the true coefficients spread in magnitude.

% TODO(students): the original text said this result "matches the FISTA
% result on the same problem", but Section 3.1 fits the clean circle library
% with LSSR, and FISTA appears only in the distractor experiment. Confirm
% which method produced the Section 3.1 result and report its coefficient.
As a check under clean conditions, we apply STLSQ to the circle-area problem of \cref{sec:circle} and retrieve $\mathcal{A} = \pi r^2$ from 30 numerically integrated area samples with the overcomplete Vandermonde library $A \in \mathbb{R}^{30 \times 11}$ whose columns are $[1, r, r^2, \ldots, r^{10}]$. With $\lambda = 0.1$, STLSQ converges after two prune-and-refit iterations, isolates the single active term $r^2$, and returns
\[
c_2 = 3.141555, \qquad |c_2 - \pi| \approx 3.7 \times 10^{-5},
\]
with every other coefficient equal to zero. This agrees with the circle-area fit of \cref{sec:circle}, which reaches the answer by a different mechanism.

\subsection{LSSR}
\label{sec:lssr}

We call the procedure used in \cref{sec:exponential} LSSR, for least squares, sparsify, and refine. LSSR is a one-pass variant of STLSQ that thresholds a single least-squares solution once and refines the surviving coefficients. For a design matrix $A \in \mathbb{R}^{N \times K}$ whose columns are the candidate functions evaluated at the sample points, and observations $b \in \mathbb{R}^{N}$, it proceeds in three steps.
\begin{enumerate}
  \item \textbf{Least squares.} Compute the dense minimizer
  $c^{(0)} = \arg\min_{c \in \mathbb{R}^{K}} \|Ac - b\|_2^2$
  with an SVD-based solve, which avoids the normal equations (\cref{rem:normal}). When $A$ is rank deficient, the SVD solve returns the minimum-norm solution.
  \item \textbf{Sparsify.} Apply a single hard threshold,
  \[
    c^{(1)}_j =
    \begin{cases}
      c^{(0)}_j, & |c^{(0)}_j| \geq \varepsilon, \\[2pt]
      0, & \text{otherwise}.
    \end{cases}
  \]
  The default cutoff $\varepsilon = 0.1 \max_i |c^{(0)}_i|$ applies to the circle problem and to the unwindowed $e^{at}$ experiment. The $10\times10$ grid uses $\varepsilon = \max_i|c^{(0)}_i|/500$, the windowed $4\times4$ grid uses the absolute cutoff $\varepsilon=0.38$, and \cref{tab:section4-matrices} lists the rule for each experiment. Let $S = \{\, j : c^{(1)}_j \neq 0 \,\}$ denote the resulting support and $A_S$ the corresponding submatrix of columns. The support $S$ depends on the scaling of the columns of $A$, and every LSSR experiment uses raw monomial columns without normalization.

  \item \textbf{Refine.} Minimize the empirical mean of the squared residual,
  \[
    \frac{1}{2N}\|A_S c_S - b\|_2^2 ,
  \]
  without a penalty term over $c_S \in \mathbb{R}^{|S|}$ with BFGS, starting from the thresholded values $c^{(1)}_S$, with a gradient tolerance of $10^{-12}$ and at most $10^{4}$ iterations.
\end{enumerate}

The hard threshold in step~2 makes support selection in LSSR a heuristic whose output depends on $\varepsilon$, on the column scaling, and on the numerical rank of $A$. The LSSR experiments generate data either by integrating the governing ordinary differential equation with Euler's method or by evaluating the closed-form target directly, which separates data-generation error from solver error. Each experiment states which of the two it uses.

\subsection{Metrics}
For a regressed coefficient vector $\hat c$, we measure the fit by the prediction mean squared error
\begin{equation}\label{eq:mse-pred}
\operatorname{MSE}_{\mathrm{pred}} = \frac{1}{N} \sum_{i=1}^{N}\big((A\hat c)_i - b_i\big)^2 = \frac{1}{N}\|A\hat c - b\|_2^2 ,
\end{equation}
where $(A\hat c)_i$ is the model prediction at the $i$th sample. Because we generate every target ourselves, we also know the true coefficient vector $c$ and measure the coefficient mean squared error with the same normalization,
\begin{equation}\label{eq:mse-coef}
\operatorname{MSE}_{\mathrm{coef}} = \frac{1}{K} \sum_{i=1}^{K}(\hat{c}_i - c_i)^2 = \frac{1}{K}\|\hat{c} - c\|_2^2 .
\end{equation}
We call these the prediction MSE and the coefficient MSE. The coefficient MSE and exact support recovery both require the true coefficients, and neither is available when the underlying formula is unknown.

\section{The Selection of the Hypothesis Library}\label{sec:example-problems}
\label{Section3}
We begin with the area of a circle, $\mathcal{A}(r)=\pi r^2$, and the polynomial $x(t) = t + t^2$, and ask how the choice of library affects reconstruction. We first fit each target with a library of monomials that contains the target terms and then repeat the fit after appending ``distractor'' functions unrelated to the target. The implementation is in the accompanying repository.

\subsection{Area of a Circle}\label{sec:circle}
We reconstruct $\mathcal{A}=\pi r^2$ from 30 area samples computed by numerical integration at radii in $[1,5]$. We fit these data with the overcomplete monomial library $[1,r,r^2,\ldots,r^{10}]$ and the least-squares thresholding procedure LSSR of \cref{sec:lssr}. The fit isolates the $r^2$ term and returns its coefficient as $\pi\approx3.14$.

\subsection{Area of a Circle with Distractor Columns}
We repeat the regression with twelve distractor functions appended to the library. For simplicity, we evaluate the response vector $b$ directly from $\pi r^2$. The library $A \in \mathbb{R}^{30 \times 23}$ consists of $[1, r, r^2,\ldots,r^{10}]$ and 12 distractor functions, among them $\sin$, $\cos$, the error function, the Airy function, the Bessel function $J_0$, the Gaussian cumulative distribution function, and the Legendre polynomials of degrees 2 and 3. We draw the radii uniformly from $[0,5]$ with seed 42, and the condition number of $A$ exceeds $10^{13}$. We run FISTA for 10{,}000 iterations over a grid of $\lambda$ and cutoff values with the step size $\eta = 1/L$ that guarantees convergence~\cite{beck2009fista}.

\begin{figure}[!htbp]
\centering
\includegraphics[width=0.82\textwidth]{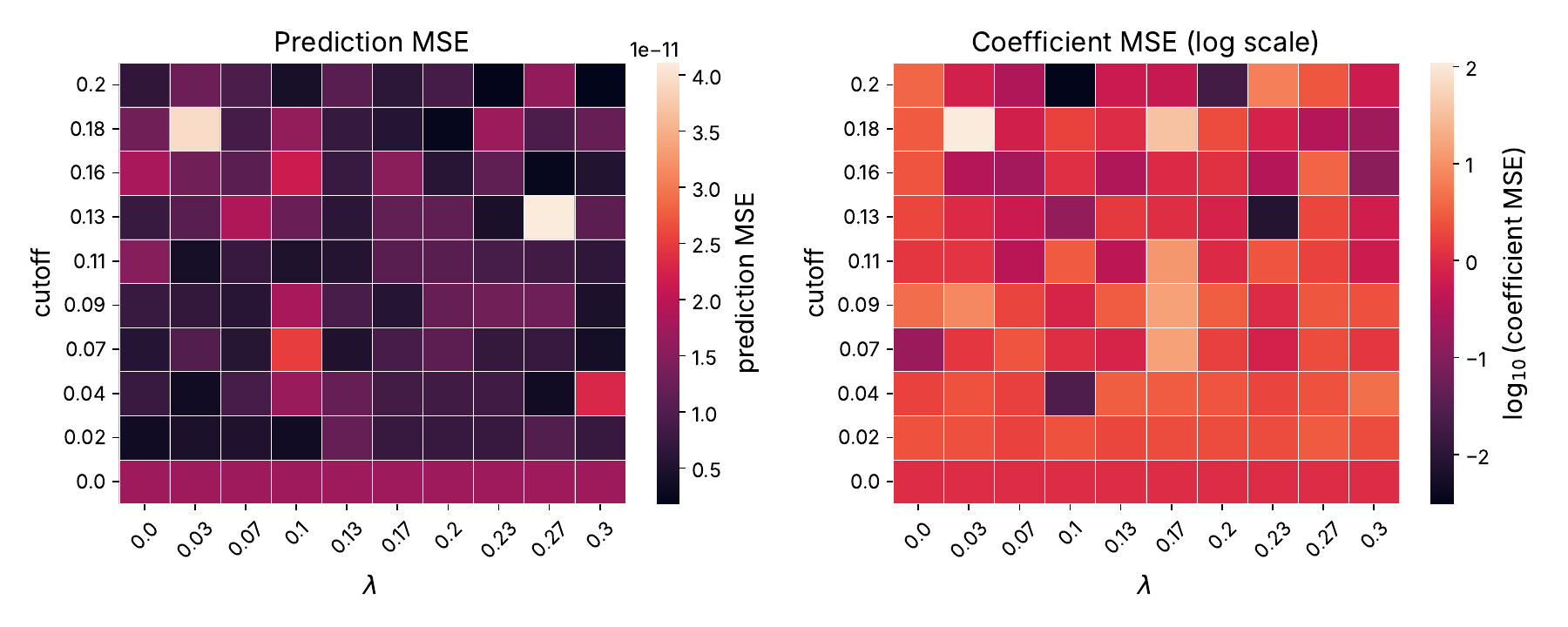}
\caption{Prediction MSE (left) and coefficient MSE (right, log scale) of the FISTA regression for the circle problem with distractor columns, over a grid of $\lambda$ and cutoff values.}
\label{fig:circle-mse}
\end{figure}

The coefficient MSE in \cref{fig:circle-mse} stays above zero at every pair $(\lambda,\text{cutoff})$, including the pair with the smallest prediction MSE. Appending the distractor functions prevented the regression from isolating the single active column $r^2$, although the monomial columns are the same as in \cref{sec:circle}.

\subsection{Polynomial Problem: $x(t) = t + t^2$}\label{sec:polynomial-problem}
We reconstruct $x(t)=t+t^2$ from data that we generated by numerical integration. Euler's method applied to $dx/dt = 1 + 2t$ with $x(0) = 0$, with 100 steps of size $\Delta t = 0.01$ on $t \in [0, 1]$, gives 101 training pairs $(t_i, x_i)$ without using the closed form. The library is the Vandermonde matrix $A \in \mathbb{R}^{101 \times 5}$ with columns $[1, t, t^2, t^3, t^4]$, which adds the spurious terms $1$, $t^3$, and $t^4$ to the two true terms. We solve $\min_c \|Ac - b\|_2^2$ by SVD and report the training MSE. We do not apply a hard threshold, because the coefficients of the spurious terms already fall to machine precision (\cref{tab:poly_coefficients}).

\begin{table}[!htbp]
\centering
\small
\caption{reconstructed coefficients for the polynomial problem compared with exact values. Training MSE $6.74 \times 10^{-32}$.}
\label{tab:poly_coefficients}
\begin{tabular}{lccc}
\toprule
Coefficient & reconstructed & Exact & Absolute Error \\
\midrule
$c_0$ & $-0.000000$ & $0$ & $\sim 2 \times 10^{-16}$ \\
$c_1$ & $0.990000$ & $1$ & $0.01$ \\
$c_2$ & $1.000000$ & $1$ & $\sim 2 \times 10^{-15}$ \\
$c_3$ & $-0.000000$ & $0$ & $\sim 1 \times 10^{-14}$ \\
$c_4$ & $0.000000$ & $0$ & $\sim 7 \times 10^{-15}$ \\
\bottomrule
\end{tabular}
\end{table}

With this small, well-conditioned library, the least-squares solve identifies the active terms. The difference between $c_1=0.99$ and the exact value $1$ comes from the Euler discretization used to generate the data. This example gives a baseline in which the samples resolve the target support.

\subsection{Polynomial Problem with Distractor Columns}
We build the expanded library as in the circle problem, with 30 values of $t$ in $[0,5]$ and $A \in \mathbb{R}^{30 \times 23}$ consisting of $[1, t, t^2,\ldots,t^{10}]$ and the same 12 distractor functions of $t$. The response is $b = t + t^2$. We run FISTA for 10{,}000 iterations over a grid of $\lambda$ and cutoff values, again with the step size that guarantees convergence~\cite{beck2009fista}, and the condition number of $A$ again exceeds $10^{13}$.

\begin{figure}[!htbp]
\centering
\includegraphics[width=0.62\textwidth]{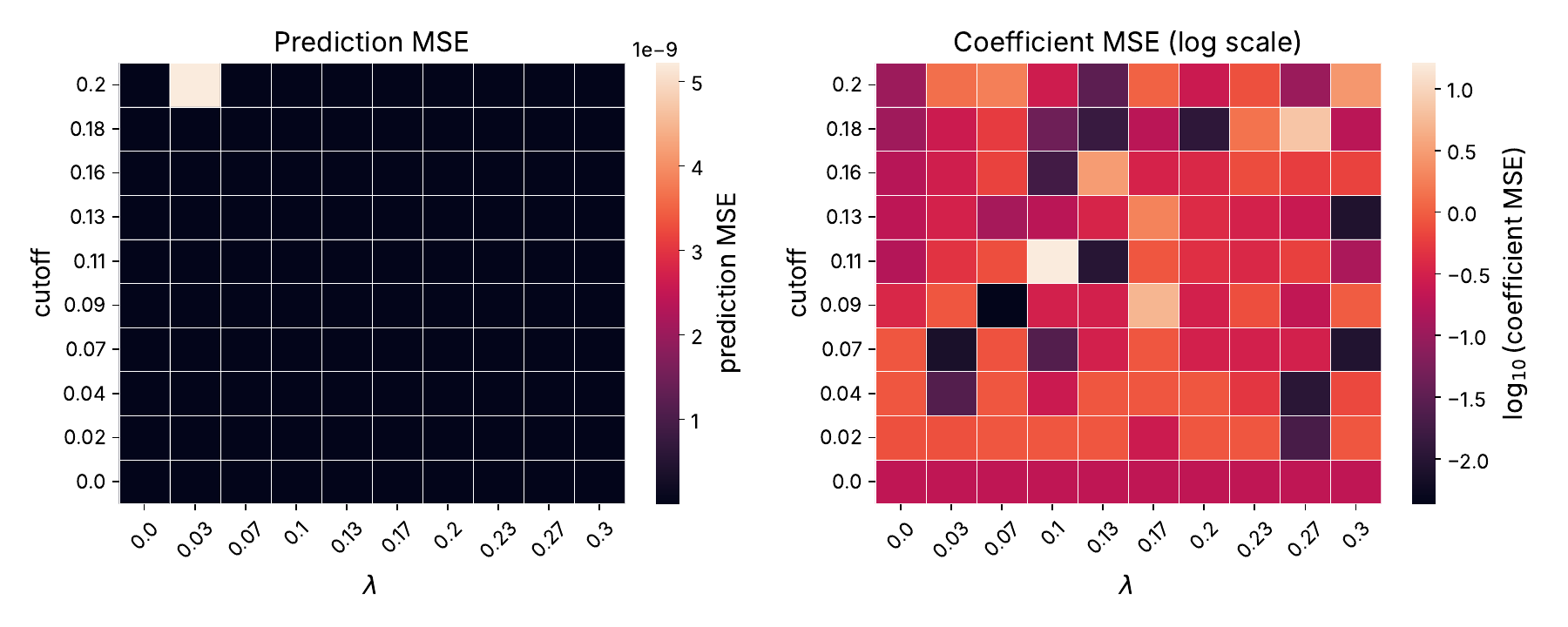}
\caption{Prediction MSE (left) and coefficient MSE (right, log scale) of the FISTA regression for the polynomial problem with distractor columns, over a grid of $\lambda$ and cutoff values.}
\label{fig:expanded-poly-mse}
\end{figure}

The coefficient MSE again stays above zero at every pair $(\lambda,\text{cutoff})$ (\cref{fig:expanded-poly-mse}). Sparse regression reconstructs both formulas from a clean library and fails once the library contains the distractor functions, which we attribute to limited data, to the ill-conditioning of $A$, or to both. As targets become more complex the library grows combinatorially and the data requirement grows with it, and \cref{Section5} returns to this growth.

\section{Finite-Basis Retrieval for $e^{t}$ and $e^{at}$}\label{sec:exponential}
\label{Section4}

We next test finite-basis coefficient reconstruction for functions whose natural representation is an infinite series. The experiments use monomial libraries for $e^t$ and $e^{at}$, whose target coefficients are the Taylor coefficients whenever the basis contains the corresponding monomials. Because these coefficients are known, the experiments measure the effects of truncation, column dependence, and solver conditioning directly.

We ask whether the regression reconstructs the active terms of the library in addition to fitting the sampled values. The candidate (Vandermonde) matrix $A$ has monomial columns evaluated at the sample points, $b$ holds the observed values, and we seek $c$ with $Ac = b$ without telling the regression which terms are active. We solve for $c$ with LSSR (\cref{sec:lssr}). We chose this simple scheme so that the failure modes of fixed-threshold sparsification appear before \cref{Section5} returns to the $\ell_1$-penalized FISTA iteration. The experiments proceed in three stages.
\begin{enumerate}
  \item \textbf{Stage 1 (polynomial).} The finite polynomial $x(t)=t+t^2$, which checks the pipeline.
  \item \textbf{Stage 2 ($e^{t}$).} The Maclaurin series of $e^{t}$, an infinite series approximated in a finite basis.
  \item \textbf{Stage 3 ($e^{at}$).} The bivariate family $e^{at}$ in a grid of monomials $a^m t^n$, whose true coefficient matrix is diagonal, with $C_{mn}=1/n!$ for $m=n$ and $C_{mn}=0$ otherwise.
\end{enumerate}
The three stages separate three failure modes (underdetermination, truncation, and collinearity), which \cref{sec:failure-modes} defines. \Cref{tab:section4-matrices} collects the design matrices and solver settings for all three stages, and every monomial column enters raw, without normalization.

\begin{table}[!htbp]
\centering
\footnotesize
\setlength{\tabcolsep}{4pt}
\caption{Design matrices and threshold rules for the experiments of \cref{sec:exponential}. The numerical rank uses the tolerance $\tau=\sigma_{\max}\max(N,K)\varepsilon_{\rm mach}$, and every condition number is that of the raw matrix. The Stage 3 experiments use three different threshold rules (\cref{sec:threshold}).}
\label{tab:section4-matrices}
\begin{tabularx}{\linewidth}{@{}l>{\raggedright\arraybackslash}Xcccc>{\raggedright\arraybackslash}X@{}}
\toprule
Stage & Sampling & $N$ & $K$ & $\kappa_2(A)$ & $\operatorname{rank}_\tau$ & Threshold rule \\
\midrule
1, polynomial & $t_i=0.01i$, $[0,1]$ & 101 & 5 & $6.65\times 10^{2}$ & 5 & none \\
2, $e^t$ & 101 pts on $[0,0.5]$, degree 7 & 101 & 8 & $3.97\times 10^{6}$ & 8 & none \\
3, unwindowed & $a\sim U[0,2]$ (30), $t$ grid $[0,1]$ (50) & 1500 & 16 & $1.21\times 10^{4}$ & 16 & $|c|<\max|c|/10$ \\
3, windowed & $a$ grid $[0,2]$ (30), $t$ grid $[0,0.5]$ (50) & 1500 & 16 & $4.99\times 10^{4}$ & 16 & $|c|<0.38$ (absolute) \\
3, $10\times10$ grid & $a,t\sim U[0,1]^2$ (1000), seed 0 & 1000 & 100 & $1.88\times 10^{13}$ & 99 & $|c|<\max|c|/500$ \\
Reduced, $a=1$ & 100 pts on $[0,1]$, degree 11 & 100 & 12 & $1.21\times 10^{8}$ & 12 & none \\
\bottomrule
\end{tabularx}
\end{table}

Two authors implemented the pipeline independently and compared results afterward. One wrote a matrix-form pipeline in notebooks and ran it through Stages 1 to 3 with threshold and refit. The other wrote \texttt{learn\_exp.py}, which works on the full bivariate grid at degree 9, solves by both the normal equations and QR/SVD, and refits with BFGS. The two implementations agree on the main result, that the SVD-based solve is stable where the normal-equation solve is not, and on the reconstructed diagonal structure at the degrees both reach. The coefficients from the two codes do not match exactly, because they use different grids, windows, degrees, and threshold rules (\cref{tab:section4-matrices}). However, since two separate codes reached the same main result, it is unlikely that the result comes from a bug in only one of them.

\subsection{Stage 1: A Finite Polynomial}

Stage 1 repeats the Euler-generated polynomial $x(t)=t+t^2$ of \cref{sec:polynomial-problem}. Least squares alone returns $c_1=0.99$ and $c_2=1.00$, and every other coefficient is below $6\times 10^{-15}$. The target is a finite polynomial, which leaves no truncation tail, and the matrix has full column rank with $\kappa_2(A)=6.65\times 10^2$. Stage 1 therefore checks that the pipeline runs correctly before Stages 2 and 3 stress it.

\subsection{Stage 2: The Maclaurin Series of $e^{t}$}

% SOURCE: learn_e_t.py. t in [0,0.5], 101 points, degree 7, exact data b = exp(t).
Stage 2 fits $e^t$ at 101 points in $[0,0.5]$ with the monomial basis $[1,t,\ldots,t^7]$, which gives $A\in\mathbb{R}^{101\times 8}$ with $\kappa_2(A)=3.97\times 10^{6}$ and full column rank. The data are exact evaluations of $e^t$. The reconstructed coefficients reproduce $1/n!$ with an error that grows steadily with $n$, from $7.2\times 10^{-12}$ at $n=0$ to $5.7\times 10^{-5}$ at $n=7$ (\cref{tab:stage2-coefficients}). The prediction MSE is $6.3\times 10^{-24}$, a root-mean-square residual of $2.5\times 10^{-12}$ and about seven orders of magnitude below the largest coefficient error. The fit matches the samples to rounding level, while the coefficients of $t^5$, $t^6$, and $t^7$ miss their Taylor values by $0.25\%$, $3.5\%$, and $29\%$.

\begin{table}[!htbp]
\centering
\small
\caption{Stage 2 coefficients for $e^t$, degree 7 on the window $[0,0.5]$, exact data. The error is the absolute deviation from the Taylor coefficient $1/n!$.}
\label{tab:stage2-coefficients}
\begin{tabular}{crrr}
\toprule
$n$ & reconstructed $c_n$ & $1/n!$ & Absolute error \\
\midrule
0 & $1.000000$ & $1.000000$ & $7.2\times 10^{-12}$ \\
1 & $1.000000$ & $1.000000$ & $1.2\times 10^{-9}$ \\
2 & $0.500000$ & $0.500000$ & $4.6\times 10^{-8}$ \\
3 & $0.166667$ & $0.166667$ & $6.8\times 10^{-7}$ \\
4 & $0.041662$ & $0.041667$ & $5.1\times 10^{-6}$ \\
5 & $0.008354$ & $0.008333$ & $2.1\times 10^{-5}$ \\
6 & $0.001340$ & $0.001389$ & $4.8\times 10^{-5}$ \\
7 & $0.000255$ & $0.000198$ & $5.7\times 10^{-5}$ \\
\bottomrule
\end{tabular}
\end{table}

We ran three controls to locate the source of this error.
\begin{enumerate}
  \item Exact evaluations of $e^t$ in place of Euler-integrated data left the error unchanged, which places its source in the truncation of an infinite series to a finite basis.
  \item Raising the polynomial degree pushed the largest coefficient errors into the new high-order terms and improved the accuracy of the low-order coefficients.
  \item Narrowing the sampling window from $[0,1]$ to $[0,0.5]$ reduced the largest coefficient error from $2.3\times 10^{-4}$ to $5.7\times 10^{-5}$ and reduced the low-order errors much more sharply, from $2.3\times 10^{-9}$ to $7.2\times 10^{-12}$ at $n=0$ and from $3.7\times 10^{-6}$ to $4.6\times 10^{-8}$ at $n=2$. The narrower window also raised $\kappa_2(A)$ from $1.16\times 10^{5}$ to $3.97\times 10^{6}$.
\end{enumerate}

\begin{figure}[!htbp]
\centering
\includegraphics[width=0.58\textwidth]{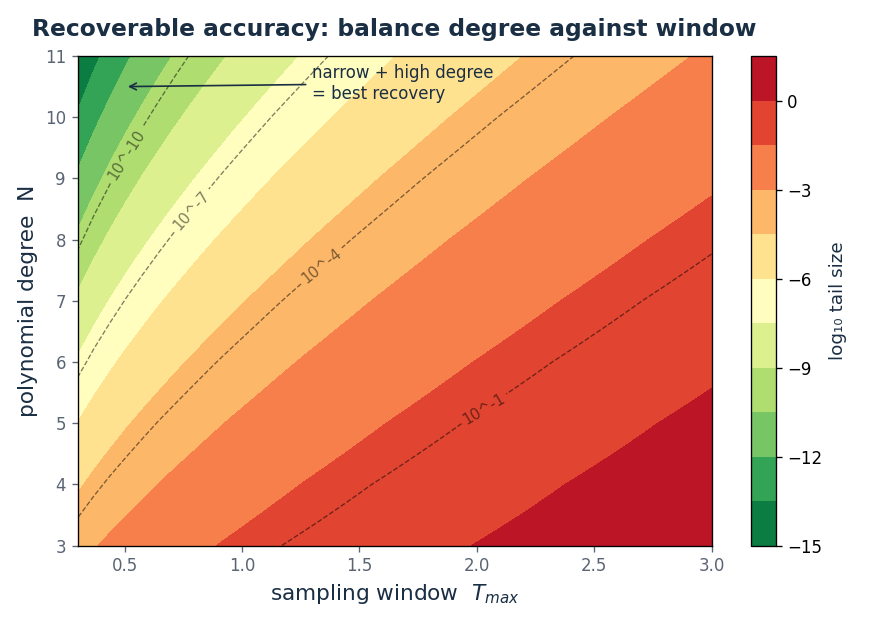}
\caption{Leading-term estimate of the truncation tail, $T_{\max}^{N+1}/(N+1)!$, as a function of polynomial degree $N$ and sampling window $T_{\max}$. The contour levels are $\log_{10}$ of the tail formula itself. Narrow windows and high degree give the smallest tail.}
\label{fig:degree-window}
\end{figure}

\subsection{Stage 3: The Bivariate Family $e^{at}$}

% SOURCE: learn_e^(at).py (unwindowed, seed 0) and learn_e_at_v4_refined.py (windowed).
Expanding $e^{at}$ in both variables gives a grid of monomials $a^m t^n$ whose true coefficient matrix is diagonal. In the first setting the grid is $4\times 4$ ($m,n\le 3$), which gives $K=16$ columns, 12 of whose coefficients should vanish. The samples cross 30 values of $a$, drawn uniformly from $[0,2]$ with seed 0, with 50 values of $t$ on a uniform grid in $[0,1]$, which gives $N=1500$. The matrix has full column rank, with $\operatorname{rank}_\tau(A)=16$, nullity $0$, and $\kappa_2(A)=1.21\times 10^{4}$.

Plain least squares returns the coefficient matrix
\begin{equation}
C=\begin{pmatrix}
\phantom{-}1.0004 & -0.0072 & \phantom{-}0.0293 & -0.0349\\
-0.0057 & \phantom{-}1.1164 & -0.4720 & \phantom{-}0.5675\\
\phantom{-}0.0122 & -0.2487 & \phantom{-}1.5148 & -1.2382\\
-0.0073 & \phantom{-}0.1509 & -0.6245 & \phantom{-}0.9535
\end{pmatrix},
\qquad
C^{\rm true}=\operatorname{diag}\!\left(1,\,1,\,\tfrac12,\,\tfrac16\right).
\label{eq:stage3-smear}
\end{equation}
Off-diagonal entries that should vanish reach $1.24$ in absolute value, and the diagonal entries are also wrong, with $C_{22}=1.51$ against a true $0.5$ and $C_{33}=0.95$ against a true $0.167$. A threshold cannot separate the two sets, because the largest off-diagonal entry exceeds every true diagonal value except the first two. Exact evaluations in place of the sampled data did not change the result, which points to the design matrix as the source of the failure. The effect persists across seeds, with largest off-diagonal entries $1.24$, $1.33$, and $1.45$ for seeds 0, 1, and 42.

% SOURCE: learn_e_at_v4_refined.py. a: 30 linspace [0,2]; t: 50 linspace [0,0.5];
% M=N=3; epsilon = 0.38 ABSOLUTE (not a fraction of max).
Narrowing the window to $t\in[0,0.5]$ and placing the $a$ samples on a uniform grid changes the outcome. The matrix is again $1500\times 16$ with full column rank, now with $\kappa_2(A)=4.99\times 10^{4}$. With the absolute threshold $\varepsilon=0.38$, exactly the four diagonal columns $(0,0),(1,1),(2,2),(3,3)$ survive, and the reconstructed support equals the true support. The refit on that support gives
\[
\operatorname{diag}(C) = (0.9997,\ 1.0094,\ 0.4465,\ 0.2598)
\quad\text{against}\quad
(1,\ 1,\ 0.5,\ 0.1667),
\]
with largest diagonal error $9.3\times 10^{-2}$ and $\|C^{\rm true}-C\|_F = 1.08\times 10^{-1}$. Exact support retrieval here comes with errors of $11\%$ and $56\%$ in the last two diagonal coefficients. Because the $4\times 4$ grid stops at $n=3$, its largest representable Taylor coefficient is $1/3!$.

\begin{figure}[!htbp]
\centering
\includegraphics[width=0.72\textwidth]{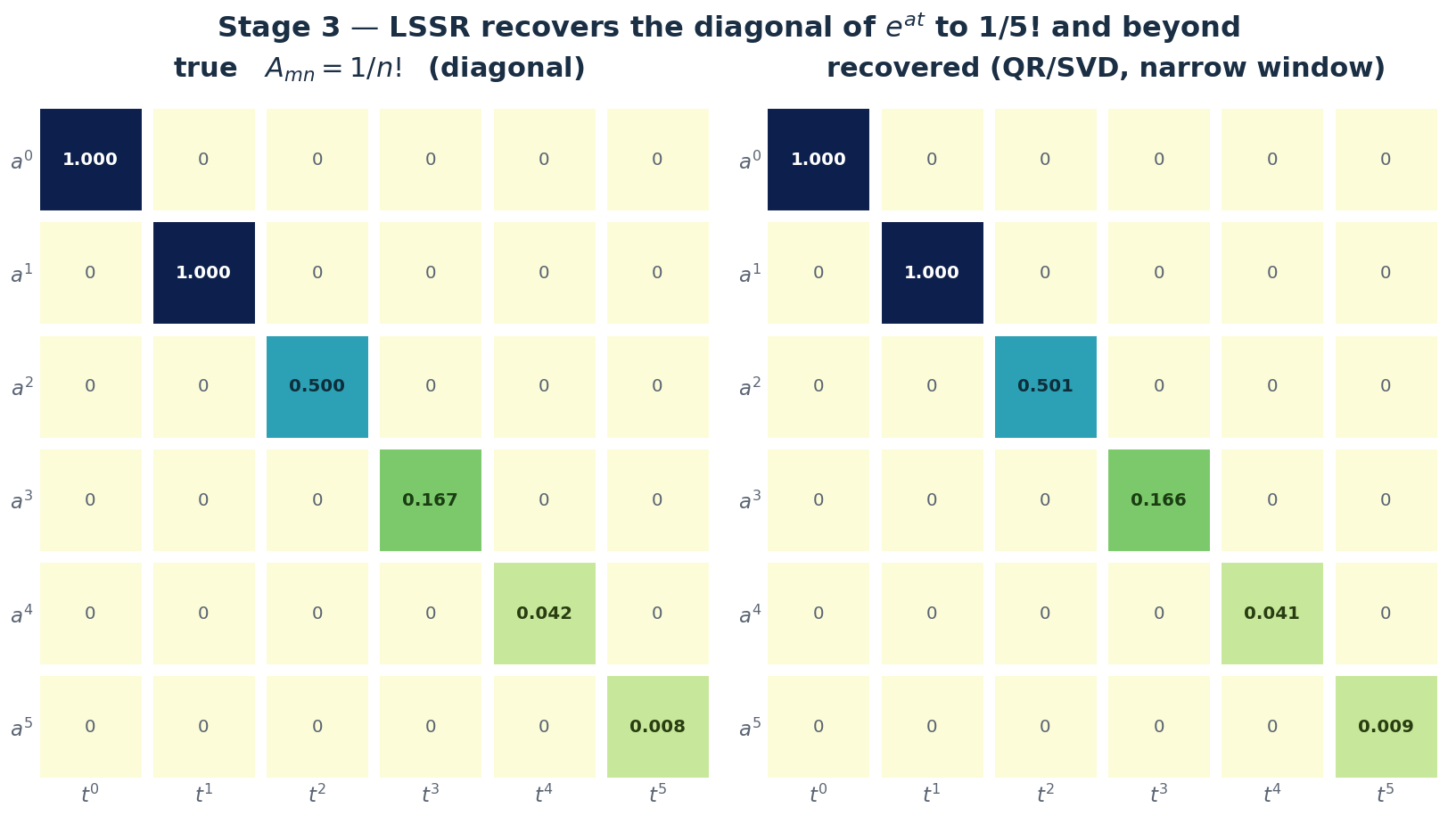}
\caption{True diagonal coefficient matrix $C_{mn}=1/n!$ (left) and the leading $6\times 6$ block of the matrix reconstructed by LSSR on the $10\times 10$ grid over $[0,1]^2$ (right), with a QR/SVD solve and threshold $\max|c|/500$. Every diagonal entry through $n=5$ is within $1.1\times 10^{-3}$ of $1/n!$, and the five off-diagonal false positives lie outside the block shown.}
\label{fig:stage3-diagonal}
\end{figure}

% SOURCE: learn_exp.py as released, M_DEG = N_DEG = 9, NUM_TRIALS = 1000, seed 0.
Reaching the $1/5!$ term requires the larger grid of \texttt{learn\_exp.py}, which uses $m,n\le 9$ ($K=100$) and 1000 samples drawn uniformly from $[0,1]^2$ with seed 0. That matrix is numerically rank deficient, with $\operatorname{rank}_\tau(A)=99$, nullity $1$, and $\kappa_2(A)=1.88\times 10^{13}$. We solve the system using QR/SVD, and apply a threshold of $\max|c|/500$. Then we refit by BFGS, reconstructing the diagonal through $n=5$,
\[
\operatorname{diag}(C)_{0:5} = (1.000002,\ 0.999927,\ 0.500509,\ 0.165746,\ 0.041430,\ 0.009427),
\]
with every entry within $1.1\times 10^{-3}$ of $1/n!$ and $\|C^{\rm true}-C\|_F = 6.0\times 10^{-3}$ (\cref{fig:stage3-diagonal}). Support retrieval at this size is imperfect, since of the eleven columns that survive six are the true diagonal entries for $n\le 5$ and five are off-diagonal false positives, and the threshold removes the four true diagonal terms for $n=6,\ldots,9$ as false negatives. The statement that the diagonal is reconstructed ``to within about $10^{-3}$ through the $1/5!$ term'' therefore refers to the $10\times 10$ grid on $[0,1]^2$, and the windowed $4\times 4$ run above stops at $1/3!$.

\subsection{The Reduced Problem: Fixing $a=1$}

% SOURCE: reduced univariate problem, degree 11, 100 points on [0,1], exact data.
Fixing $a=1$ reduces the coefficient matrix to a $12$-vector for $e^{t}$ alone at degree 11. On 100 exact samples in $[0,1]$ the matrix has full column rank and $\kappa_2(A)=1.21\times 10^{8}$. The QR/SVD solve gives $\|c-c^{\rm true}\|_2 = 1.2\times 10^{-7}$. This is the accuracy floor one should expect, because $1/10!\approx 2.8\times 10^{-7}$ is itself of that size and the last two Taylor coefficients sit at the level of the solver error even with exact data.

% TODO(students): condition numbers above 1/eps_mach (about 4.5e15), such
% as 1.04e21 and 1.40e21 in Table 4, 2.20e16 in Section 4.6, and 1.16e19
% and 1.88e25 in Table 9, cannot be computed in double precision. Report
% them as "> 1e16", or report kappa_2(A)^2 in place of kappa_2(A^T A).
Solving the same system through the normal equations does not give a reproducible answer. Here $\kappa_2(A^{\mathsf T}A)=1.36\times 10^{16}$ exceeds $1/\varepsilon_{\rm mach}\approx 4.5\times 10^{15}$, the Gram matrix is numerically singular, and rounding dominates the computed solution. Its error varies by more than two orders of magnitude under changes that should not matter (\cref{tab:solver-comparison}). Across the four settings of \cref{tab:solver-comparison}, the QR/SVD error stays between $5.5\times 10^{-8}$ and $1.1\times 10^{-6}$, while the normal-equation error ranges from $0.60$ to $105.6$ and changes from one setting to the next.

\begin{table}[!htbp]
\centering
\small
\caption{Reconstruction error $\|c-c^{\rm true}\|_2$ by solver, fixed $a=1$, degree 11, exact data. The QR/SVD error stays small across sampling choices, while the normal-equation error varies widely, because $\kappa_2(A^{\mathsf T}A)$ exceeds the reciprocal of machine epsilon in every row.}
\label{tab:solver-comparison}
\begin{tabular}{llccc}
\toprule
Samples & Window & $\kappa_2(A^{\mathsf T}A)$ & Normal equations & QR / SVD \\
\midrule
100  & $[0,1]$   & $1.36\times 10^{16}$ & $0.60$  & $1.2\times 10^{-7}$ \\
1000 & $[0,1]$   & $1.86\times 10^{16}$ & $1.15$  & $1.3\times 10^{-7}$ \\
100  & $[0,0.5]$ & $1.04\times 10^{21}$ & $105.6$ & $5.5\times 10^{-8}$ \\
1000 & $[0,0.5]$ & $1.40\times 10^{21}$ & $16.3$  & $1.1\times 10^{-6}$ \\
\bottomrule
\end{tabular}
\end{table}

The full bivariate grid shows the same contrast. At $m,n\le 9$ with 1000 samples, the QR/SVD pipeline reaches $\|C^{\rm true}-C\|_F = 6.0\times 10^{-3}$ and the normal-equation pipeline reaches $27.5$, with diagonal entries such as $3.14$ and $-5.87$ where the true values are $0.042$ and $0.0002$.

\begin{remark}\label{rem:normal}
For a matrix $A$ with full column rank and singular values $\sigma_1\ge\cdots\ge\sigma_K>0$, the matrix $A^{\mathsf T}A$ has eigenvalues $\sigma_i^2$, and $\kappa_2(A^{\mathsf T}A)=\kappa_2(A)^2$~\cite{golub2013matrix,higham2002accuracy}. The normal equations therefore inherit a squared condition number and lose more accuracy in floating point than QR or SVD, which factor $A$ directly. For the degree-11 reduced problem, $\kappa_2(A)=1.21\times 10^{8}$ and $\kappa_2(A^{\mathsf T}A)=1.36\times 10^{16}$, and the second value explains why the normal-equation column of \cref{tab:solver-comparison} has no stable value.
\end{remark}

\subsection{Three Failure Modes}\label{sec:failure-modes}

The experiments above separate three failure modes that differ in cause and remedy. Underdetermination and collinearity are properties of the design matrix, while truncation is a property of the library relative to the target.

\begin{definition}[Underdetermination]
A system $Ac=b$ is underdetermined when $A$ does not have full column rank, in which case its least-squares solution is not unique. Sampling more points, or shrinking the library, until $A$ has full column rank removes this failure.
\end{definition}

\begin{definition}[Truncation]
A finite library truncates a target when the expansion of the target in the library functions has infinitely many terms. For the Maclaurin series of $e^t$ and the monomial basis of degree $N$, the omitted tail is
\[
e^{t} - P_N(t) = \sum_{n=N+1}^{\infty} \frac{t^n}{n!}.
\]
\end{definition}

\begin{definition}[Collinearity]
The columns of $A$ are collinear when some columns are nearly linear combinations of others. Substantially different coefficient vectors then fit the data almost equally well, and coefficient weight spreads across columns that should vanish.
\end{definition}

The leading term of the truncation tail has size $T_{\max}^{N+1}/(N+1)!$ (\cref{fig:degree-window}). A wide window enlarges the tail through the power of $T_{\max}$ and a higher degree shrinks it through $(N+1)!$, which couples the two choices. The Stage 2 window control shows that narrowing the window reduces the truncation error and raises the condition number of $A$. The Stage 1 target is a finite polynomial, which the monomial library represents exactly.

Collinearity is a property of the design matrix, and exact noise-free data do not remove it. The three failure modes are independent, and the Stage 3 experiments show truncation and collinearity occurring without underdetermination. Every Stage 3 matrix with $m,n\le 3$ has full column rank at every sample count tested, from $N=16$ to $N=10{,}000$, yet the coefficient error never falls below about $1.4$ and fluctuates between $1.4$ and $5.7$ without a downward trend past $N\approx 30$ (\cref{fig:conditioning-saturation}, right). Thresholding after a least-squares solve removes small coefficients but leaves nearly dependent columns indistinguishable. Column scaling, the choice of basis, the sampling design, regularization, and stability checks all bear on this problem.

\subsection{Limitations of the Fixed Threshold}\label{sec:threshold}

% SOURCE: threshold sweep recomputed on the Stage 2 matrix (degree 7, [0,0.5]).
The Stage 3 experiments use different threshold rules, $\max|c|/10$ for the unwindowed run, the absolute value $0.38$ for the windowed run, and $\max|c|/500$ for \texttt{learn\_exp.py} (\cref{tab:section4-matrices}). This subsection concerns the relative rule $|c_j| < \varepsilon\max_k|c_k|$.

The relative rule fails because the true coefficients span many orders of magnitude. In the Stage 2 problem the true values run from $1$ down to $1/7!\approx 2.0\times 10^{-4}$, and the $10\%$ rule keeps four of the eight true terms and discards every term past $1/3!$. Loosening $\varepsilon$ to $2\%$ keeps five terms and loosening it to $0.5\%$ keeps six. Keeping all eight requires $\varepsilon$ below $1/7!\approx 0.02\%$, because $1/6!$ and $1/7!$ are below $0.2\%$ of the leading coefficient. On the degree-11 reduced problem the spread is wider, from $1$ down to $1/11!\approx 2.5\times 10^{-8}$. The small coefficients are the correct values of $1/n!$ for large $n$, and a relative cutoff cannot distinguish a small true coefficient from a small spurious one. A threshold loose enough to keep the small true terms also keeps small spurious ones, and once every true coefficient survives, the threshold removes almost nothing and the pipeline reduces to plain least squares.

\begin{figure}[!htbp]
\centering
\includegraphics[width=0.82\textwidth]{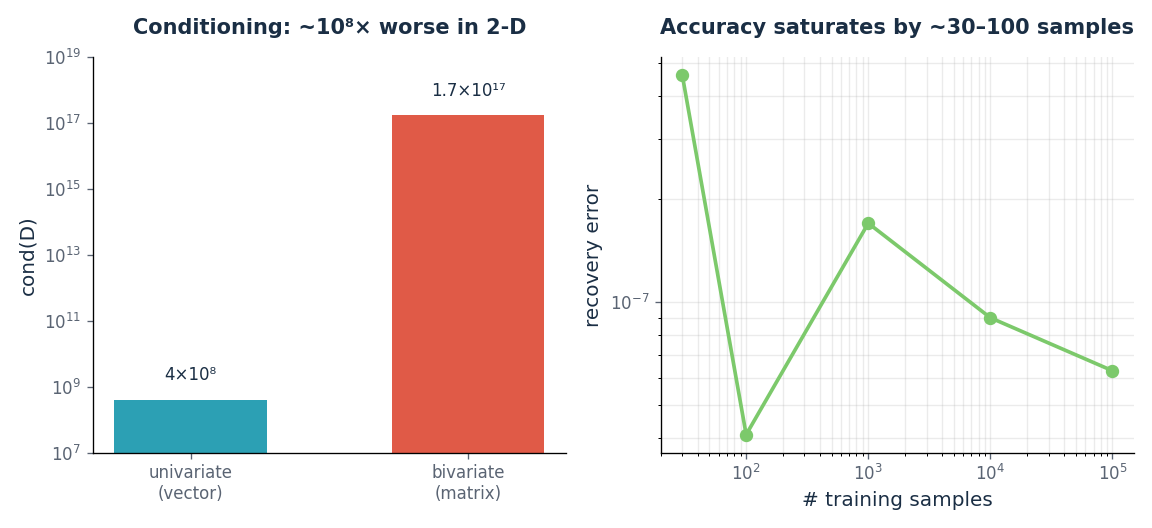}
\caption{Left, condition number of $A$ for the univariate ($a=1$) form and the bivariate grid at matched degree, computed on raw columns. At degree 11 the bivariate form is $1.7\times 10^{8}$ times worse. Right, coefficient error against sample count for the $4\times 4$ bivariate grid. The matrix has full column rank at every sample count shown, from $N=16$ upward, and the error stops improving past $N\approx 30$ and fluctuates between about $1.4$ and $5.7$.}
\label{fig:conditioning-saturation}
\end{figure}

% SOURCE: conditioning comparison, degree 11, window [0,1], 1000 samples.
The $e^{at}$ problem admits two formulations, the full two-variable fit on a grid of monomials and the reduced fit with $a=1$ fixed. At degree 11 with 1000 samples, the reduced matrix has $\kappa_2(A)=1.30\times 10^{8}$ against $2.20\times 10^{16}$ for the bivariate grid at the same degree, a factor of $1.7\times 10^{8}$. At degree 9 the factor is $4.7\times 10^{6}$, and the factor grows with the degree (\cref{fig:conditioning-saturation}, left). The reduced formulation also has fewer unknowns and lacks the off-diagonal slots that absorb numerical error in the bivariate fit, but it requires knowing $a=1$ in advance. The full formulation must also discover that $a$ and $t$ enter through the product $at$, which makes it a larger and worse-conditioned coefficient problem.

\subsection{Summary}

With exact, noise-free data and finite monomial libraries, we reconstructed the coefficients of an exact polynomial to machine precision, the Maclaurin coefficients of $e^{t}$ to between $10^{-11}$ and $10^{-5}$ depending on order, and the diagonal coefficients of $e^{at}$ to within $10^{-3}$ through the $1/5!$ term on the $10\times 10$ grid. On the smaller windowed grid the regression reconstructed the support of $e^{at}$ exactly while missing the last two coefficients by $11\%$ and $56\%$. Even with exact data, all three failure modes of \cref{sec:failure-modes} appeared. Sampling enough points removes underdetermination, and every Stage 3 matrix already had full column rank, which leaves truncation and collinearity as the limiting effects. Coupling the polynomial degree to the sampling window controls truncation at some cost in conditioning. Additional samples do not repair collinearity, and thresholding after a least-squares solve repairs it in part. The fixed relative threshold also discards small true coefficients along with spurious ones, and this weakness motivates the $\ell_1$-penalized fits of \cref{Section5}.

\section{Compositional Functions and Independent Libraries}\label{sec:compositional}
\label{Section5}

In \cref{Section3}, sparse regression struggled as the library grew, from limited data, from the ill-conditioning of $A$, or from both. In \cref{Section4}, nearly dependent columns of $A$ caused failures that more data did not fix. This section asks whether data or condition number matters more for libraries built from composed functions, whose columns differ by composition and are therefore closer to independent. The trigonometric examples enlarge the candidate set from hundreds to thousands of columns and measure how much data support reconstruction needs. The algebraic examples then fit coefficients inside prescribed square-root and cube-root templates for the distance, quadratic, and Cardano formulas. Every fit in this section uses FISTA~\cite{beck2009fista}, and the implementation for the sine problems is in the accompanying repository.

\subsection{Retrieving $\sin(x^2 + y^2)$}
\label{reconstructions}
\begin{figure}[!htbp]
\centering
\begin{minipage}[t]{0.49\textwidth}
\centering
\includegraphics[width=\linewidth]{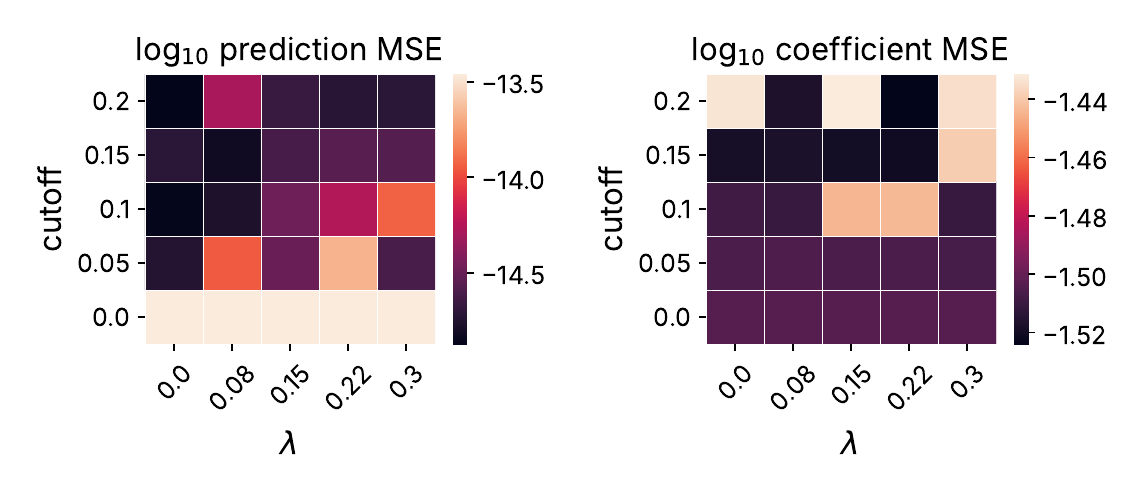}
\end{minipage}
\hfill
\begin{minipage}[t]{0.49\textwidth}
\centering
\includegraphics[width=\linewidth]{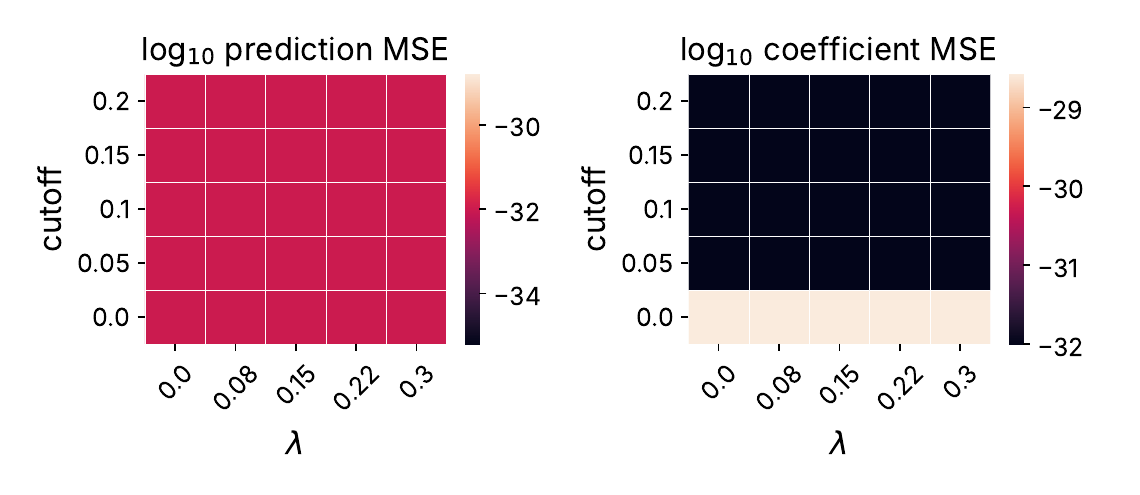}
\end{minipage}
\caption{Prediction and coefficient MSE on log scale for $\sin(x^2+y^2)$ over a grid of $\lambda$ and cutoff values, with $N=30$ (left, $A\in\mathbb{R}^{30\times519}$) and $N=1000$ (right, $A\in\mathbb{R}^{1000\times519}$). With 1000 samples both errors fall to machine precision. Errors equal to exactly zero are drawn at $10^{-32}$.}
\label{fig:sin-basic-mse}
\end{figure}

% TODO(students): define Q_{3,3} and Q_{2,2} where they first appear. Also,
% a,b in {0,1,2} gives 9 monomials x^a y^b, not 8. Say whether the constant
% is excluded. State that the target sin(x^2+y^2) is itself a column of the
% library with inner coefficients fixed at 1, so retrieval here means
% selecting the correct column.
The first target is $\sin(x^2 + y^2)$, which we fit from 30 data points and then from 1000, over a grid of cutoff values and $\lambda$. We represent every function $\sin(f(x,y))$ with $f(x,y) \in Q_{3,3}$, where $Q_{m,n}$ refers to all functions span\{$x^iy^j | 0 \leq i \leq m, 0 \leq j \leq n$\}. From this, $A$ has 519 columns, and $A \in \mathbb{R}^{30 \times 519}$. The library's size is a result of combinatorial growth due to the composition present in such a simple target. With 30 data points, $\kappa_2(A)\approx 88$, the rank of $A$ is 30, and the nullity is 489. The prediction MSE becomes small while the coefficient MSE stays above zero (\cref{fig:sin-basic-mse}, left), because the regression spreads the coefficients across the library, as expected for an underdetermined system.

With 1000 points, $\kappa_2(A)$ rises to about $1.6\times 10^{4}$, the rank rises to 518, and the nullity falls to 1. Both MSEs reach machine precision (\cref{fig:sin-basic-mse}, right), and the fitted support consists of the single target column $\sin(x^2+y^2)$. Additional data helped this library despite its larger condition number, in contrast to the dependent monomial columns of \cref{Section4}.

\subsection{Retrieving $\sin(\sqrt{x^2 + y^2})$}

\begin{figure}[!htbp]
\centering
\begin{minipage}[t]{0.49\textwidth}
\centering
\includegraphics[width=\linewidth]{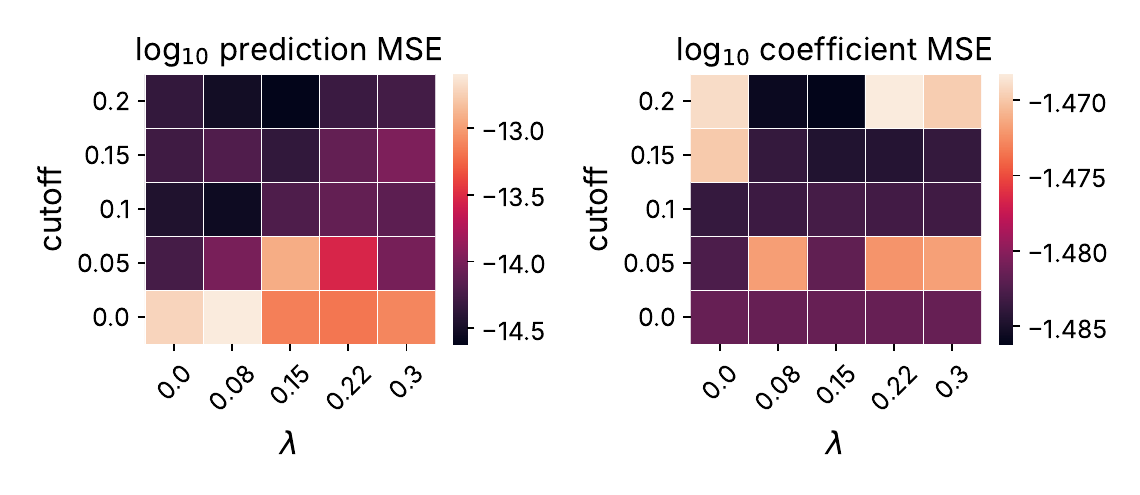}
\end{minipage}
\hfill
\begin{minipage}[t]{0.49\textwidth}
\centering
\includegraphics[width=\linewidth]{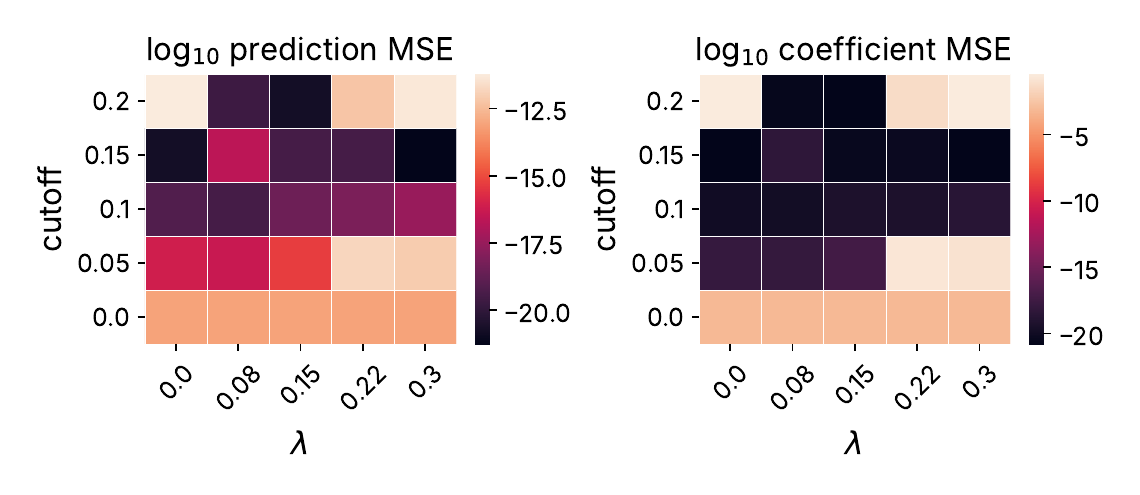}
\end{minipage}
\caption{Prediction and coefficient MSE on log scale for $\sin(\sqrt{x^2+y^2})$ with $N=30$ (left) and $N=1000$ (right), $K=1539$.}
\label{fig:sin-mid-mse}
\end{figure}

The next target, $\sin(\sqrt{x^2+y^2})$, requires two further sets of columns, $\sin(\sqrt{f(x,y)})$ and $\sin(f(x,y)^2)$ for $f(x,y) \in Q_{2,2}$, which give $A \in \mathbb{R}^{30 \times 1539}$. With 30 points, $\kappa_2(A)\approx 50$, the rank is 30, and the nullity is 1509. The underdetermined behavior of \cref{reconstructions} reappears despite the smaller condition number (\cref{fig:sin-mid-mse}, left). With 1000 points, $\kappa_2(A)\approx 1.7\times 10^{6}$, the rank is 957, and the nullity is 582. The full linear system remains rank deficient, and the residual alone does not determine a unique coefficient vector. The penalized fit nevertheless selects the target column $\sin(\sqrt{x^2+y^2})$, and both MSEs reach machine precision (\cref{fig:sin-mid-mse}, right). Exact support reconstruction here means that the regression returns the sparse solution consisting of the target column, and this experiment does not establish uniqueness among all coefficient vectors consistent with the samples.

\subsection{Recovering $\sin(\sqrt{x^2 + y^2} +\cos(x^2+y^2))$}
\begin{figure}[!htbp]
\centering
\includegraphics[width=0.55\textwidth]{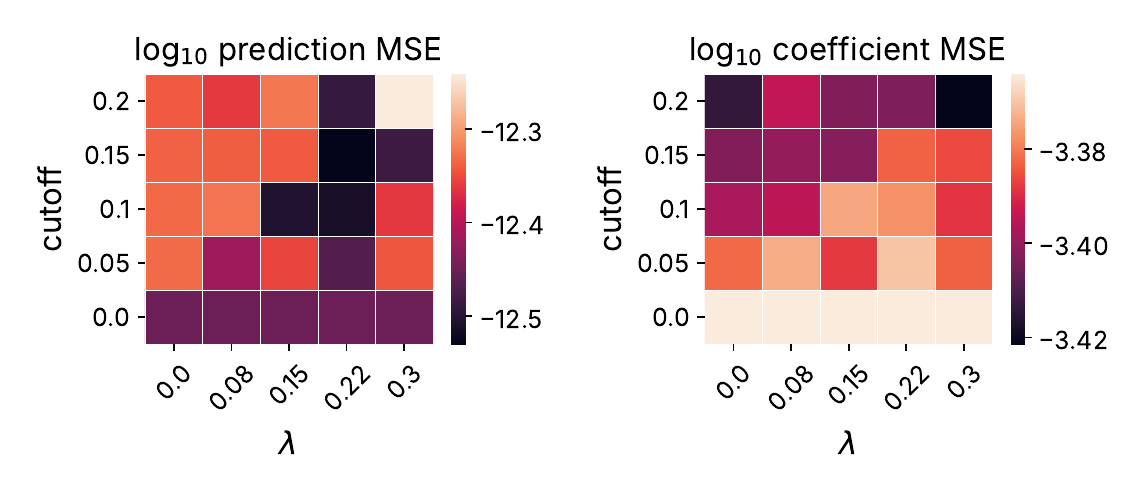}
\caption{Prediction and coefficient MSE on log scale for $\sin(\sqrt{x^2+y^2}+\cos(x^2+y^2))$ with $N=2000$ and $K=8163$. The coefficient MSE stays above zero at every pair $(\lambda,\text{cutoff})$.}
\label{fig:sin-hard-mse}
\end{figure}

For the final target, $\sin(\sqrt{x^2+y^2}+\cos(x^2+y^2))$, the library also contains every function of the form $\pm\sin(f(x,y)) \pm\cos(f(x,y))$ with $f(x,y) \in Q_{2,2}$. Here $A\in \mathbb{R}^{2000 \times 8163}$, with $\kappa_2(A)\approx 9.6\times 10^{5}$, rank 1925, and nullity 6238. Covering most plausible combinations required more than 8000 columns, and functions of similar form still lie outside the column space of $A$. With 2000 rows and 8163 columns the system is underdetermined, and the regression again returns a dense coefficient vector with a small prediction MSE (\cref{fig:sin-hard-mse}). With 10{,}000 data points, $\kappa_2(A)\approx 2.7 \times 10^{10}$ and the fitted support consists of the single target column. \Cref{tab:sin-summary} collects the three experiments.

\begin{table}[!htbp]
\centering
\small
\caption{Trigonometric compositions, with library size, numerical rank, and whether the fitted support at the best pair $(\lambda,\text{cutoff})$ consisted of the single target column (exact support).}
\label{tab:sin-summary}
\begin{tabular}{lrrrrcc}
\toprule
Target & $N$ & $K$ & rank & nullity & $\kappa_2(A)$ & Exact support \\
\midrule
$\sin(x^2+y^2)$ & 30 & 519 & 30 & 489 & $88$ & no \\
$\sin(x^2+y^2)$ & 1000 & 519 & 518 & 1 & $1.6\times10^{4}$ & yes \\
$\sin(\sqrt{x^2+y^2})$ & 30 & 1539 & 30 & 1509 & $50$ & no \\
$\sin(\sqrt{x^2+y^2})$ & 1000 & 1539 & 957 & 582 & $1.7\times10^{6}$ & yes \\
$\sin(\sqrt{x^2+y^2}+\cos(x^2+y^2))$ & 2000 & 8163 & 1925 & 6238 & $9.6\times10^{5}$ & no \\
$\sin(\sqrt{x^2+y^2}+\cos(x^2+y^2))$ & 10000 & 8163 & -- & -- & $2.7\times10^{10}$ & yes \\
\bottomrule
\end{tabular}
\end{table}

In each experiment, more samples turned a dense, underdetermined solution into exact support retrieval despite a larger condition number. The library and its data requirement, however, grow combinatorially with the complexity of the target. This growth affects every sparse regression method applied to an underdetermined system, and it limits both how far fixed-library regression extends and how practical sparse symbolic regression is for data from real experiments.

\subsection{The Distance Formula}\label{sec:distance}

The next three examples differ from the trigonometric ones. We give the method the outer structure of each formula, a square root or a cube root, and the method chooses the active terms inside that structure and finds their coefficients. The formulas increase in difficulty from the distance formula to the quadratic formula to Cardano's formula.

The distance between two points $(x_1,y_1)$ and $(x_2,y_2)$ is
\begin{equation}
d = \sqrt{(x_2-x_1)^2 + (y_2-y_1)^2}. \label{eq:distance}
\end{equation}
Its radicand, a sum of squares, is nonnegative for all real inputs.

\subsection*{Data generation}
We draw $x_1, y_1, x_2, y_2$ independently and uniformly from $[-5, 5]$ and compute $d$ from \eqref{eq:distance}. We discard pairs with $(x_1 - x_2)^2 + (y_1 - y_2)^2 \le 10^{-3}$, because the slope of the square root becomes unbounded at coincident points. The training set has 2000 points and the test set has 500. The labels come from the formula itself and the method receives the square-root template, and this experiment therefore tests whether the method finds the active terms and their coefficients inside a known template.

\subsection*{Hypothesis and Retrieval}
We fit a hypothesis with an outer linear part in $(x_1,y_1,x_2,y_2)$ plus the square root of a full degree-two monomial basis in the same four variables,
\begin{equation}
\hat{d} = \xi_0 + \xi_1 x_1 + \xi_2 y_1 + \xi_3 x_2 + \xi_4 y_2 + \xi_5\sqrt{S}, \label{eq:distance-hyp}
\end{equation}
where
\begin{equation}
\begin{aligned}
S ={}& \xi_6 + \xi_7 x_1 + \xi_8 y_1 + \xi_9 x_2 + \xi_{10} y_2
+ \xi_{11}x_1^2 + \xi_{12}y_1^2 + \xi_{13}x_2^2 + \xi_{14}y_2^2 \\
&+ \xi_{15}x_1y_1 + \xi_{16}x_1x_2 + \xi_{17}x_1y_2
+ \xi_{18}y_1x_2 + \xi_{19}y_1y_2 + \xi_{20}x_2y_2 .
\end{aligned}
\label{eq:distance-S}
\end{equation}
The true formula does not use the outer linear terms $\xi_1, \dots, \xi_4$ or most of the terms in $S$, and we include them so that the method must choose the correct terms. We fit the coefficients with FISTA and a backtracking step size by minimizing
\begin{equation}
\frac{1}{2N} \sum_{n=1}^{N} \left( \hat{d}_n - d_n \right)^2
  + \lambda \sum_{j \neq 0,\,5} |\xi_j|,
\qquad \lambda = 10^{-4}.
\label{eq:distance-objective}
\end{equation}
We leave $\xi_0$ and $\xi_5$ unpenalized, because they set the overall size of the formula. Each of 6 random starts runs for 8000 iterations, and we keep the start with the smallest training error. After fitting, we set every coefficient with $|\xi_j| < 0.01$ to zero.

The template has a scale freedom, since multiplying every coefficient in $S$ by $s^2$ and dividing $\xi_5$ by $s$ leaves the predictions unchanged. To compare with the exact formula, we divide every coefficient in $S$ by $\xi_{11}$ and multiply $\xi_5$ by $\sqrt{\xi_{11}}$, which sets $\xi_{11} = 1$. After normalization and thresholding, the method keeps 7 of the 21 candidate terms, which match the distance formula (\cref{tab:distance}), and the threshold sets all four outer linear terms to zero. The training error is $1.5 \times 10^{-9}$ and the test error is $1.8 \times 10^{-9}$. This fit succeeds without the continuation method that Cardano's formula requires in \cref{sec:cardano}.

\begin{table}[!htbp]
\centering
\small
\caption{reconstructed coefficients for the distance formula and their exact values. All other coefficients, including the outer linear terms, are zero after thresholding. $^\dagger$The scale normalization sets this value to 1.}
\label{tab:distance}
\begin{tabular}{lcc}
\toprule
Coefficient & reconstructed & Exact \\
\midrule
$\xi_5$ (coeff.\ of $\sqrt{S}$)              & 1.000  & 1  \\
$\xi_{11}$ (coeff.\ of $x_1^2$ in $S$)$^\dagger$ & 1.000  & 1  \\
$\xi_{12}$ (coeff.\ of $y_1^2$ in $S$)       & 1.000  & 1  \\
$\xi_{13}$ (coeff.\ of $x_2^2$ in $S$)       & 1.000  & 1  \\
$\xi_{14}$ (coeff.\ of $y_2^2$ in $S$)       & 1.000  & 1  \\
$\xi_{16}$ (coeff.\ of $x_1 x_2$ in $S$)     & $-2.000$ & $-2$ \\
$\xi_{19}$ (coeff.\ of $y_1 y_2$ in $S$)     & $-2.000$ & $-2$ \\
\bottomrule
\end{tabular}
\end{table}

\subsection{The Quadratic Formula}\label{sec:quadratic}
The quadratic equation
\begin{equation}
\label{eq:quadratic}
x^2 + b x + c = 0
\end{equation}
has the two roots
\begin{equation}
\label{eq:quadratic-solution}
x = -\frac{b}{2} \pm \frac{1}{2}\sqrt{b^2 - 4c}.
\end{equation}
The discriminant $b^2 - 4c$ determines the nature of the roots, and we study the case $b^2 - 4c > 0$ of two distinct real roots. The formula has a simple compositional structure, a linear part in $(b, c)$ plus the square root of a second polynomial, which makes it the natural next step in complexity.

\subsection*{Data generation}

We compute the training roots with Newton's method~\cite{suli2003numerical}, which solves \eqref{eq:quadratic} iteratively and never uses \eqref{eq:quadratic-solution}. We draw $b$ and $c$ uniformly from $[-10, 10]$ and keep the pairs with $b^2 - 4c > 0$. Newton's method started at $x_0 = +10$ converges to the root with $+\sqrt{\cdot}$, and started at $x_0 = -10$ it converges to the root with $-\sqrt{\cdot}$. The same random draws of $(b, c)$ therefore give two datasets of 100 pairs $((b, c), x)$, one for each root.

\subsection*{Hypothesis and Retrieval}

We fit a hypothesis with the compositional structure of the quadratic formula and unknown coefficients, with a full degree-two monomial basis inside the square root,
\begin{equation}
\label{eq:quad-hypothesis}
\hat{x} = \xi_0 + \xi_1 b + \xi_2 c + \xi_3 \sqrt{S},
\qquad
S = \xi_4 + \xi_5 b + \xi_6 c + \xi_7 b^2 + \xi_8 c^2 + \xi_9 bc.
\end{equation}

Before fitting this template, we test whether the data require a square root. Polynomial fits of degree up to 12 fail to reproduce it, with errors on 200 new points that fall from 0.090 at degree 2 to 0.026 at degree 4, rise to 23.3 at degree 12, and stay between 0.2 and 0.7 near the boundary $b^2 = 4c$ at every degree. The polynomial test leaves other outer functions open, and we also tried $\operatorname{arcsinh}(\cdot)$, $\sin(\cdot)$, and $\tanh(\cdot)$ as the outer function, with the same inner polynomial, the same method, and 6 random starts. The square-root template gave the smallest training error, about $10^{-9}$, against $1.9 \times 10^{-3}$ for $\operatorname{arcsinh}$, the next best. This comparison uses the $+$ root and compares training errors.

The true formula uses few of the terms in \eqref{eq:quad-hypothesis}, and we include the rest so that the method must choose. We fit the coefficients with FISTA and a backtracking step size, an $\ell_1$ penalty of $\lambda = 10^{-5}$ on all coefficients, and 8 random starts of 15000 iterations each, and we keep the best start. After fitting, we set every coefficient with $|\xi_j| < 0.01$ to zero. As in \cref{sec:distance}, we fix the scale freedom between $\xi_3$ and $S$ by setting $\xi_7 = 1$. After normalization and thresholding, the remaining coefficients match the quadratic formula for both roots (\cref{tab:quadratic}), with training errors of $2.7 \times 10^{-10}$ for the $+$ root and $1.1 \times 10^{-8}$ for the $-$ root.

\begin{table}[!htbp]
\centering
\small
\caption{reconstructed coefficients for the two roots of the quadratic formula and their exact values. All other coefficients are zero after thresholding. $^\dagger$The scale normalization sets this value to 1.}
\label{tab:quadratic}
\begin{tabular}{lccc}
\toprule
Coefficient & reconstructed ($+$ root) & reconstructed ($-$ root) & Exact \\
\midrule
$\xi_1$ (coeff.\ of $b$)                     & $-0.500$ & $-0.500$ & $-\frac{1}{2}$ \\
$\xi_3$ (coeff.\ of $\sqrt{S}$)              & $0.500$  & $-0.500$ & $\pm\frac{1}{2}$ \\
$\xi_6$ (coeff.\ of $c$ in $S$)              & $-4.000$ & $-3.999$ & $-4$ \\
$\xi_7$ (coeff.\ of $b^2$ in $S$)$^\dagger$  & $1.000$  & $1.000$  & $1$ \\
\bottomrule
\end{tabular}
\end{table}

The two roots differ in the sign of $\xi_3$, as the $\pm$ in \eqref{eq:quadratic-solution} predicts, and in both cases the radicand is $b^2 - 4c$. The quadratic formula is an easy case, with a single square root and a small library. Cardano's formula in \cref{sec:cardano} is harder, because its nested roots require more structure prescribed by hand and its library grows quickly.

\subsection{Cardano's Formula}\label{sec:cardano}
Scipione del Ferro, Niccol\`o Tartaglia, and Girolamo Cardano found a formula in the 16th century that solves the depressed cubic
\begin{equation}
\label{eq:depressed-cubic}
x^3 + px + q = 0,
\end{equation}
which a change of variable that removes the $x^2$ term produces from the general cubic $x^3 + ax^2 + bx + c = 0$~\cite{quanta2022cubic}. The formula gives a root as
\begin{equation}
\label{eq:cardano-formula}
x = \sqrt[3]{-\frac{q}{2} + \sqrt{S}} + \sqrt[3]{-\frac{q}{2} - \sqrt{S}},
\qquad
S = \frac{q^2}{4} + \frac{p^3}{27}.
\end{equation}
The radicand $S$ determines how the formula behaves. When $S \geq 0$ the square root is real and the formula returns a real root. When $S < 0$ the inner square root is imaginary, and the real-radical formula has no real value although the cubic has three real roots. This case is the \emph{casus irreducibilis}, in which the roots cannot be written with real radicals~\cite{degraaf_galois}. The sign of $S$ matches the sign of $4p^3 + 27q^2$, and the curve $4p^3 + 27q^2 = 0$ separates the two regimes.

\subsection*{Data generation}

We compute the training roots with Newton's method~\cite{suli2003numerical}, which never uses Cardano's formula. We draw $p$ and $q$ uniformly from $[-5, 5]$ and keep the pairs with $S > 0.01$, which lie in the one-real-root regime with a small margin from the boundary. Newton's method starts at $x_0 = 1 + \max(|p|, |q|)$, and we keep a root $t$ when $|t^3 + pt + q| < 10^{-8}$ at convergence. The training set has 2000 pairs $((p, q), t)$ and the test set has 500.

\subsection*{Hypothesis and Retrieval}

% TODO(students): L is linear and S omits p^2 q and p q^2, so the inner
% expressions do not form a full degree-three basis. Either describe them
% accurately or add the missing monomials.
We fit a hypothesis with the compositional structure of Cardano's formula and unknown coefficients, writing the inner expressions in a full degree-three monomial basis in $(p, q)$,
\begin{equation}
\label{eq:cubic-hypothesis}
\hat{t} = \xi_0
\left(
\sqrt[3]{L + \sqrt{S}} + \sqrt[3]{L - \sqrt{S}}
\right),
\end{equation}
where
\begin{align}
L &= \xi_1 + \xi_2 p + \xi_3 q, \\
S &= \xi_4 + \xi_5 p + \xi_6 q + \xi_7 p^2 + \xi_8 q^2
     + \xi_9 pq + \xi_{10} p^3 + \xi_{11} q^3.
\end{align}
As before, the extra monomials force the method to choose. The method receives the nested radical form and reconstructs the coefficients and the active terms. We minimize the mean squared error together with an $\ell_1$ penalty~\cite{tibshirani1996lasso},
\begin{equation}
\label{eq:cubic-objective}
\min_{\xi}\;
\frac{1}{2N}\sum_{n=1}^{N}
\big(\hat{t}(p_n, q_n) - t_n\big)^2
+ \lambda \sum_{j \geq 1} |\xi_j|,
\qquad \lambda = 10^{-4},
\end{equation}
and leave $\xi_0$ unpenalized because it sets the overall scale.

\subsection*{Continuation}
% TODO(students): say whether the whole continuation chain starts from one
% random initialization, or the final exact-cube-root run alone does.
Plain FISTA struggles here, because the derivative of the cube root, $\frac{1}{3}|x|^{-2/3}$, becomes unbounded near $x = 0$ and many training points have $L \pm \sqrt{S}$ close to zero. We therefore replace $\sqrt[3]{x}$ with the smoothed version
\begin{equation} \operatorname{cbrt}_\varepsilon(x) = \frac{x}{(x^2 + \varepsilon^2)^{1/3}},
\end{equation}
which stays close to $\sqrt[3]{x}$ when $|x|$ is not small and has a bounded derivative. We solve the problem for $\varepsilon = 3, 1, 0.3, 0.1, 0.03, 0.01, 0.003, 0.001$ in turn, with 2000 iterations for each $\varepsilon$ and each solve started from the previous answer. A final run of 4000 iterations, from one random start, uses the exact cube root without the $\ell_1$ penalty ($\lambda = 0$).

The template has a scale freedom, since multiplying $L$ by $s$ and $S$ by $s^2$ and dividing $\xi_0$ by $\sqrt[3]{s}$ leaves the predictions unchanged. We fix it by scaling so that $\xi_3 = -\frac{1}{2}$ and then set every coefficient with $|\xi_j| < 0.01$ to zero. The remaining coefficients match Cardano's formula (\cref{tab:cardano}). The training error is $1.8 \times 10^{-5}$ and the test error is $1.6 \times 10^{-5}$, three to five orders of magnitude larger than in \cref{sec:distance,sec:quadratic}, and the same loss of accuracy appears as a small error in $\xi_{10}$ ($0.0367$ against $1/27 \approx 0.0370$).

\begin{table}[!htbp]
\centering
\small
\caption{reconstructed coefficients for Cardano's formula and their exact values. All other coefficients are zero after thresholding. $^\dagger$The scale normalization sets this value to $-\frac{1}{2}$.}
\label{tab:cardano}
\begin{tabular}{lcc}
\toprule
Coefficient & reconstructed & Exact \\
\midrule
$\xi_0$                                      & $1.000$   & $1$ \\
$\xi_3$ (coeff.\ of $q$ in $L$)$^\dagger$    & $-0.500$  & $-\frac{1}{2}$ \\
$\xi_8$ (coeff.\ of $q^2$ in $S$)            & $0.250$   & $\frac{1}{4}$ \\
$\xi_{10}$ (coeff.\ of $p^3$ in $S$)         & $0.0367$  & $\frac{1}{27} \approx 0.0370$ \\
\bottomrule
\end{tabular}
\end{table}

\subsection*{Sweeping the coefficient plane}
\begin{figure}[!htbp]
\centering
\includegraphics[width=0.46\textwidth]{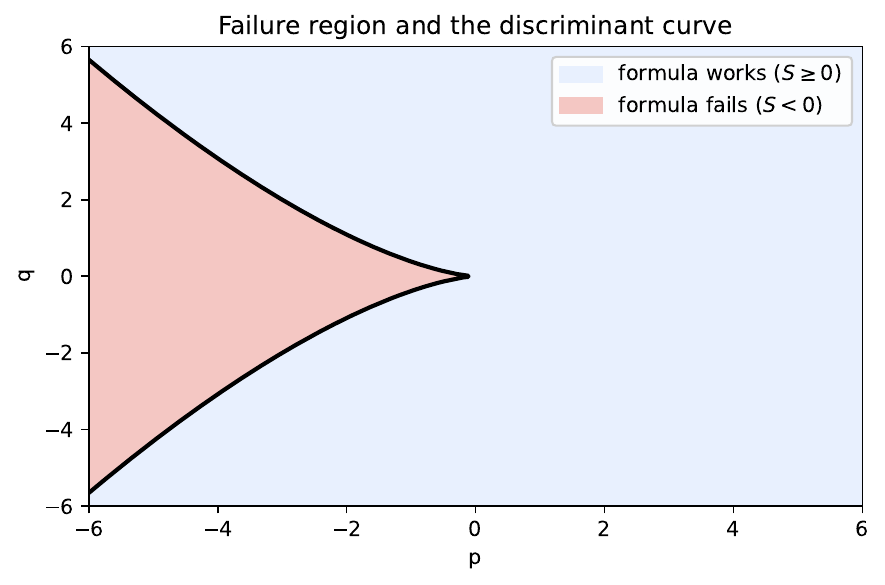}
\caption{Sign of the fitted radicand $S$ on a $400\times400$ grid over $p,q\in[-6,6]$, which extends beyond the training range $[-5,5]$. The learned boundary follows the curve $4p^3+27q^2=0$, and the $150$ disagreeing points (of $160{,}000$) lie in a thin band along it.}
\label{fig:cardano-sweep}
\end{figure}

Correct coefficients show that the template fits the training data, and a further check tests the template away from those data. We evaluate the sign of the learned $S$ on a $400 \times 400$ grid over $p, q \in [-6, 6]$, which extends beyond the training range $[-5,5]$. The learned sign agrees with the sign of $4p^3 + 27q^2$ at $99.91\%$ of the grid points, and the 150 disagreeing points (of 160{,}000) lie in a thin band along the curve $4p^3 + 27q^2 = 0$, where the small error in $\xi_{10}$ shifts the boundary slightly (\cref{fig:cardano-sweep}). On this grid the fitted radicand has the sign of the true radicand and the fitted template locates the same boundary, a result that depends on the radical structure built into the template.

\subsection{Summary}
Additional data did little for the library of dependent columns in \cref{Section4}. The libraries of \cref{reconstructions} to \cref{sec:cardano} had more independent columns, and more training data improved reconstruction even as the condition numbers grew. In these sampled examples, adding rows was the most effective way to improve reconstruction, and interpreting a condition number required the rank, nullity, scaling, and singular values alongside it. Harder targets need more data because their libraries grow combinatorially, which makes fixed-library regression expensive even for simple compositional targets. The cost rises further for real experiments and observational studies, where each additional data point is harder to collect, and extending the method to more complex problems will require more efficient and targeted ways to build the library.

\section{Stirling's Approximation}
\label{sec:stirling}

Stirling's approximation gives a target whose leading terms are known and whose full series is infinite, like $e^t$ in \cref{Section4}. A library holding the four leading terms alone would leave the regression nothing to remove, and we therefore give STLSQ an overcomplete library and let it choose the terms. We then vary the library size to measure its effect on retrieval.

\subsection{Setup}

Stirling's approximation is~\cite{nist2010handbook}
\[
n! \sim \sqrt{2\pi n}
\left(\frac{n}{e}\right)^n,
\qquad\text{so}\qquad
\ln(n!)
\approx
\frac{1}{2}\ln(2\pi)
+n\ln n
-n
+\frac{1}{2}\ln n .
\]
Its four leading terms are $1$, $n$, $\ln n$, and $n\ln n$, and our candidate library adds six competing functions to these four,
\[
\Phi(n)=
\left[
1,\,
n,\,
\ln n,\,
n\ln n,\,
n^{-1},\,
n^{-2},\,
\sqrt{n},\,
n^2,\,
n^2\ln n,\,
n^3
\right].
\]
The inverse powers allow the method to pick up corrections beyond the leading terms. The data are $b_i=\ln(n_i!)=\ln\Gamma(n_i+1)$ for $n_i=5,6,\ldots,499$, which gives 495 data points, and row $i$ of $A$ is $\Phi(n_i)$.

\subsection{Sparse Retrieval with STLSQ}

The candidate functions differ greatly in scale, and the raw ten-term matrix has $\kappa_2(A)\approx2.79\times10^{12}$. We therefore normalize each column to unit Euclidean norm. After each least-squares solve on the normalized columns, we remove every column whose coefficient has magnitude below $\lambda=0.02$, and we stop when every remaining coefficient clears this cutoff. This cutoff that we define here differs from the relative threshold of \cref{sec:stlsq}. We report every coefficient in the original, unnormalized scale.

With QR solves, STLSQ keeps eight of the ten candidates, $1$, $n$, $\ln n$, $n\ln n$, $1/n$, $\sqrt{n}$, $n^2$, and $n^2\ln n$. The five largest coefficients are
\[
c_0=0.919057,\quad c_n=-1.000037,\quad
c_{\ln n}=0.499744,\quad c_{n\ln n}=1.000005,\quad
c_{1/n}=0.082604,
\]
and these five terms match Stirling's series through the $1/n$ correction. The other three retained terms, $\sqrt{n}$, $n^2$, and $n^2\ln n$, are absent from the series. Their coefficients ($2.52\times10^{-4}$, $-2.04\times10^{-8}$, and $2.29\times10^{-9}$) look small, but $n^2$ and $n^2\ln n$ reach $10^5$ to $10^6$ on the sample range. Together the three terms contribute up to $4.1\times10^{-3}$ to the fitted values, more than three orders of magnitude above the residual, and they offset small errors in the leading coefficients.

\subsection{Retrieving a Higher-Order Correction}

The $1/n$ column allows a comparison with the first correction in the full logarithmic series~\cite{nist2010handbook},
\[
\ln(n!)
=
\frac{1}{2}\ln(2\pi)
+n\ln n
-n
+\frac{1}{2}\ln n
+\frac{1}{12n}
-\frac{1}{360n^3}
+\cdots .
\]
The theoretical coefficient of $1/n$ is $1/12\approx0.08333$. The ten-term library returns $0.082604$, and the libraries that keep the four leading terms and $1/n$ (\cref{sec:stirling-size}) return $0.083149$, which shows the regression picking up a correction beyond the leading terms. The same correction explains the constant-term error of the four-term library (first row of \cref{tab:library-size}). Without a $1/n$ column, the remaining coefficients absorb the effect of $1/(12n)$, mostly through the constant, which comes out as $0.940935$. The five-term supports give a constant of $0.918971$, within $3.3\times10^{-5}$ of the true value $\tfrac12\ln(2\pi)\approx0.918939$.

\subsection{QR and SVD}

We solve each least-squares step inside STLSQ in two ways, by QR factorization ($A=QR$, $Rc=Q^{\mathsf T}b$) and by SVD ($A=U\Sigma V^{\mathsf T}$, $c=V\Sigma^{-1}U^{\mathsf T}b$)~\cite{trefethen1997numerical}. After normalization the ten-term matrix has $\kappa_2(A_{\mathrm{norm}})\approx3.30\times10^6$, and the normal-equation matrix would have $\kappa_2(A_{\mathrm{norm}}^{\mathsf T}A_{\mathrm{norm}})\approx1.09\times10^{13}$, which matches $\kappa_2(A_{\mathrm{norm}})^2$. QR and SVD keep the same eight terms with residual $\|Ac-b\|_2\approx1.74\times10^{-6}$, and the choice between these two stable solvers leaves the result unchanged.

\subsection{Effect of Library Size}\label{sec:stirling-size}

\begin{figure}[!htbp]
\centering
\includegraphics[width=0.46\textwidth]{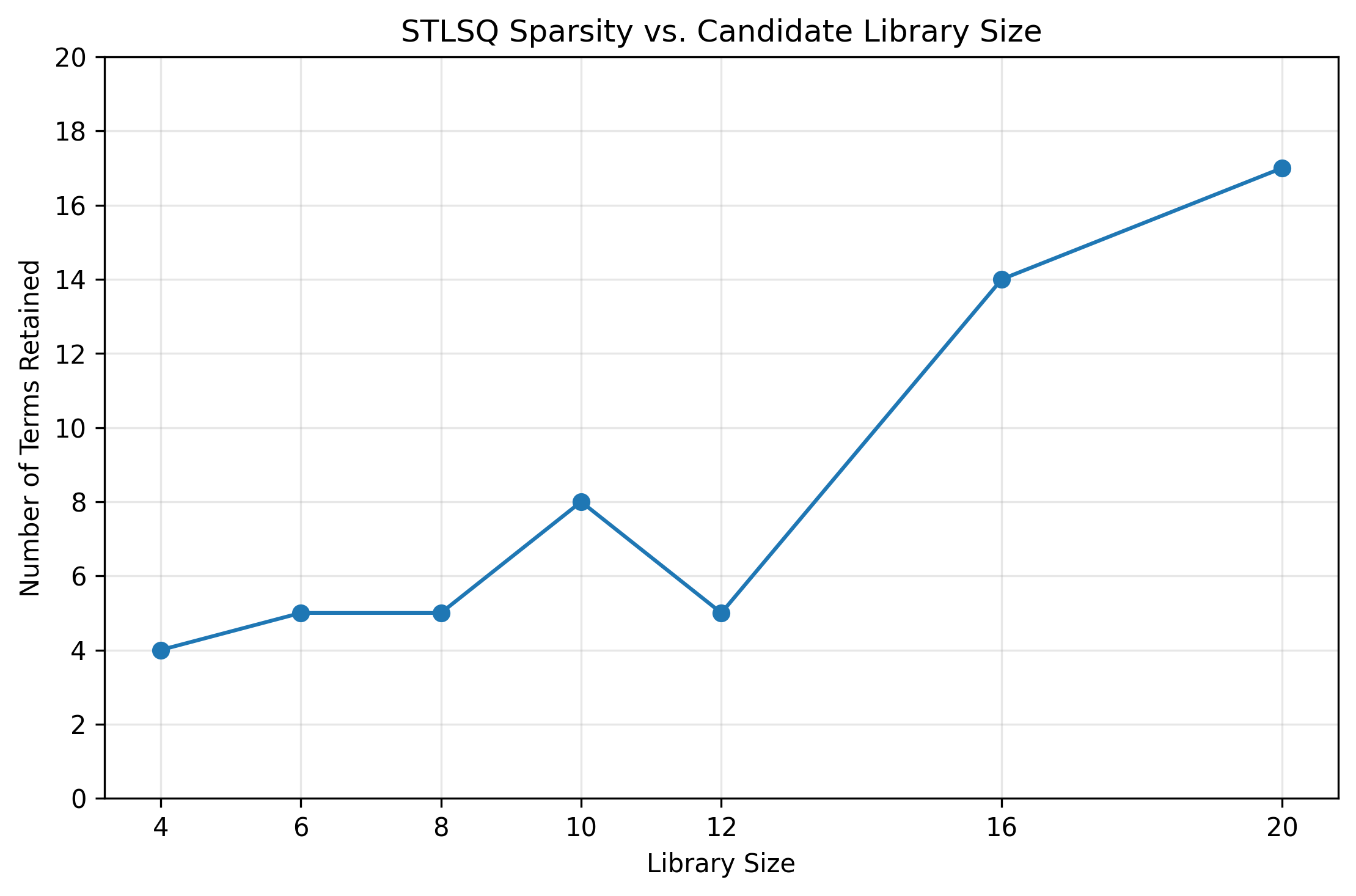}
\caption{Number of terms STLSQ keeps as the candidate library grows. The largest libraries keep many extra terms despite residuals below $10^{-8}$.}
\label{fig:stirling-sparsity}
\end{figure}

% TODO(students): list the columns added in the 16- and 20-term libraries.
To measure the effect of library size, we repeat STLSQ on nested libraries with the same data, the cutoff $\lambda=0.02$, and QR solves after column normalization (\cref{tab:library-size}, \cref{fig:stirling-sparsity}). Starting from the four leading terms, the six-term library adds $1/n$ and $1/n^2$, the eight-term library adds $\sqrt{n}$ and $n^2$, the ten-term library adds $n^2\ln n$ and $n^3$ (the library $\Phi$ above), and the twelve-term library adds $1/n^3$ and $n^3\ln n$.

\begin{table}[!htbp]
\centering
\small
\caption{Effect of library size on STLSQ retrieval for $\ln(n!)$. $\kappa_2(A)$ is the condition number of the raw (unnormalized) design matrix.}
\label{tab:library-size}
\begin{tabular}{ccccc}
\toprule
Library Size &
$\kappa_2(A)$ &
Terms Kept &
$c_0$ Error &
Residual \\
\midrule
4  & $3.39\times10^{4}$  & 4  & $2.20\times10^{-2}$ & $7.77\times10^{-3}$ \\
6  & $5.75\times10^{6}$  & 5  & $3.27\times10^{-5}$ & $7.36\times10^{-6}$ \\
8  & $1.58\times10^{9}$  & 5  & $3.27\times10^{-5}$ & $7.36\times10^{-6}$ \\
10 & $2.79\times10^{12}$ & 8  & $1.18\times10^{-4}$ & $1.74\times10^{-6}$ \\
12 & $3.80\times10^{14}$ & 5  & $3.27\times10^{-5}$ & $7.36\times10^{-6}$ \\
16 & $1.16\times10^{19}$ & 14 & $1.74$ & $7.46\times10^{-9}$ \\
20 & $1.88\times10^{25}$ & 17 & $16.65$ & $2.01\times10^{-10}$ \\
\bottomrule
\end{tabular}
\end{table}

Reconstruction is most successful at moderate library sizes, where the six-, eight-, and twelve-term libraries each keep the same five functions, the four leading Stirling terms and $1/n$. The fixed cutoff makes the ten-term library an exception. In its first solve, the normalized coefficients of $\sqrt{n}$, $n^2$, and $n^2\ln n$ lie between $0.05$ and $0.07$, just above $\lambda=0.02$, and all three survive. Adding $1/n^3$ and $n^3\ln n$ shifts weight among the columns and pushes those three coefficients below $0.01$, and the twelve-term run removes them. The support therefore depends on where the cutoff sits relative to a few borderline coefficients, the weakness found in \cref{sec:threshold}. The 16-term library keeps 14 functions and the 20-term library keeps 17, and these two fits reach residuals of $7.46\times10^{-9}$ and $2.01\times10^{-10}$ while missing the constant term by $1.74$ and $16.65$. Over the same range of library sizes, $\kappa_2(A)$ grows from about $10^{4}$ to about $10^{25}$. For this target, the six- to twelve-term libraries give the best balance of sparsity, conditioning, and interpretability.

\section{Limitations and Further Work}\label{sec:future}

The experiments in this paper are controlled, with synthetic data, candidate libraries that we choose in advance, and, in most cases, a known true coefficient vector, which lets us measure coefficient error and support recovery directly. A real discovery problem lacks this information. When the formula is unknown, one can test prediction on held-out samples, repeat the fit on resampled data, and vary the regularization parameter, but the true coefficient vector is unavailable for comparison. A useful next benchmark would separate three effects that some of our experiments mix, namely irrelevant columns added to the library, perturbations of the observed values, and numerical error introduced during data generation. Repeating each experiment over many random seeds would also show how often we reconstruct the same support.

Several of the hardest examples use more library columns than data points. Future reports on such cases should record the matrix dimensions, numerical rank, nullity, column norms, and singular values, because a finite condition number computed from the nonzero singular values of a wide matrix does not imply that the coefficients are identifiable. The same examples should be rerun with column normalization, orthogonal polynomial bases, and different sampling distributions, to separate instability caused by the target function from instability caused by the coordinates that represent the library~\cite{gautschi1990vandermonde,higham2002accuracy}.

The thresholding rule in LSSR is too rigid, and the exponential experiments show a fixed relative cutoff deleting true Taylor coefficients and keeping spurious coefficients of similar size. The elastic-net penalty of Zou and Hastie~\cite{zou2005elasticnet} could help when correlated columns should be retained as a group. The SR3 framework of Zheng et al.~\cite{zheng2019sr3} would allow different sparsity penalties to be tested on the same library, and the stability selection of Meinshausen and B\"uhlmann~\cite{meinshausen2010stability} would measure whether a reported support survives subsampling. Any comparison among these methods should simplify the reconstructed expressions before scoring them, since two different coefficient vectors can represent the same formula.

The compositional examples also make a strong assumption, since the trigonometric and radical experiments prescribe part of the symbolic syntax before coefficient fitting begins. A larger symbolic regression pipeline could generate candidate syntax with a grammar, an expression-tree search, or a neural sequence model, as in the work of Petersen et al.~\cite{petersen2021deep}, Cranmer~\cite{cranmer2023pysr}, and Kamienny et al.~\cite{kamienny2022end}, and then solve the coefficient problem inside each proposed structure. Filters based on symmetry, separability, dimensional consistency, domain restrictions, and repeated subexpressions could prune the candidates before we build the full design matrix. Such experiments would separate the construction of a formula from the estimation of its coefficients more cleanly.

The quadratic and Cardano experiments suggest several concrete tests. Both rely on branch selection and on the regions where the chosen real-radical expression is defined. Sampling near the discriminant boundary would test how the fitted square-root and cube-root templates behave near the curve where the discriminant vanishes. Tracking both roots of the quadratic, all three roots of the cubic, and complex-valued branches would extend the current single-branch experiments to a fuller algebraic benchmark. The same templates should also be tested with measurement noise, with missing variables, and with libraries that intentionally omit one correct term.

\section{Conclusion}\label{sec:conclusion}

We studied sparse symbolic regression with a prescribed candidate library on a sequence of benchmarks, namely finite polynomial and geometric formulas, truncated exponential series, enlarged trigonometric libraries, algebraic formulas fitted inside prescribed templates, and the logarithm of Stirling's series. We evaluated ordinary least squares, threshold-and-refit procedures, and $\ell_1$-regularized iterations by their prediction error and, using the known ground truth, by their coefficient and support errors.

The failures had distinct numerical sources. Wide libraries admitted many coefficient vectors with comparable residuals, nearly dependent columns produced unstable supports even with exact data, and truncated series left an approximation error controlled by the polynomial degree and the sampling interval. The normal equations amplified rounding error in the most ill-conditioned exponential example. In the Stirling experiment, STLSQ reconstructed the four leading terms and the $1/n$ correction from libraries of moderate size, the four-term library pushed the omitted correction into the constant term, and the largest libraries reached residuals of $7.5\times10^{-9}$ and $2.0\times10^{-10}$ with constant terms off by $1.74$ and $16.65$. Additional samples restored exact support retrieval when the regression was underdetermined and left near-dependence among columns in place. The distance, quadratic, and Cardano experiments reconstructed the correct active coefficients inside prescribed outer templates.

Fixed-library sparse regression reconstructs the intended support when the true terms belong to the library, the data constrain their coefficients, and the numerical representation permits stable support selection. In our experiments a small prediction residual did not establish any of these conditions. As the allowed compositions grow more elaborate, library construction and coefficient identifiability become the main constraints. Our conclusions hold within the reported synthetic domains, prescribed libraries, and optimization choices, and the accompanying code and synthetic data allow each claim to be checked experiment by experiment.

\section*{Code and Data Availability}
\label{sec:code-availability}
The project's GitHub repository, \url{https://github.com/delostrinos/ours_research_program}, contains all code used to generate the results in this paper, including the STLSQ, ISTA, and FISTA implementations, the LSSR pipeline of \cref{sec:exponential}, and the data-generation and plotting scripts for every experiment.

\section*{Declaration of Generative AI Use}
\label{sec:ai-declaration}
We used ChatGPT 5.6 Sol and Claude Opus 4.8, as well as various other models available to us during this project, for three purposes: writing and debugging code, checking our algebra, and formatting the manuscript in \LaTeX{} and suggesting edits to improve the clarity of text we had written. The authors wrote the manuscript. The authors ran all experiments, and the code used to produce every result in this paper is available in the repository linked above. We validated each numerical result against the known solutions of our synthetic test problems, and we reviewed and verified all code, derivations, and text that AI assistance tools produced or modified. The authors take full responsibility for the content of this paper.

\section*{Acknowledgments} 
J. Adriazola acknowledges support from the U.S. National Science Foundation under award PHY-2316622. The authors are grateful to Arizona State University's Online Undergraduate Research Scholars (OURS) program for supporting the undergraduate research that made this project possible.

\begingroup
\small
\bibliographystyle{siuro/siamplain}
\bibliography{references,ours_repo}

\endgroup

\end{document}